\documentclass[10pt,twocolumn,letterpaper]{article}

\usepackage[pagenumbers]{cvpr} 

\usepackage{tikz}
\usepackage[table]{xcolor}
\usetikzlibrary{arrows.meta,positioning,calc,fit,backgrounds}
\usepackage{pgfplots}
\pgfplotsset{compat=1.18}
\usepackage{multirow}
\definecolor{seriesblue}{HTML}{2A78D6}  
\definecolor{inkmuted}{HTML}{898781}    
\definecolor{gridline}{HTML}{E1E0D9}
\definecolor{axisline}{HTML}{C3C2B7}
\definecolor{tunedorange}{HTML}{D9822B} 

\newcommand{\method}{GateWAM\xspace}
\newcommand{\mfp}{MFP\xspace}
\newcommand{\zt}{\mathbf{z}_t}

\newcommand{\hd}[1]{\begin{tabular}[b]{@{}c@{}}#1\end{tabular}}
\newcommand{\std}[1]{{\scriptsize$\pm$#1}}

\definecolor{cvprblue}{rgb}{0.21,0.49,0.74}
\usepackage[pagebackref,breaklinks,colorlinks,allcolors=cvprblue]{hyperref}
\usepackage{xcolor}
\usepackage{fontawesome5}

\def\confName{CVPR}
\def\confYear{2027}

\title{Look Back, Look Ahead, Act Now: Bridging World Prediction and Robot Action}

\author{Zuoxu Wang\quad Davood Soleymanzadeh \quad Minghui Zheng \quad Xiao Liang\textsuperscript{*} \\ [6pt]
\normalsize Texas A\&M University \\
{\tt xliang@tamu.edu} \\ [4pt]
\href{https://001-wang.github.io/GateWAM/}{\textcolor{blue}{\faGlobe~Webpage}}
}

\makeatletter
\g@addto@macro\@maketitle{%
  \vspace{-0.4cm}
  \par\noindent
  \includegraphics[
    width=\textwidth,
    trim=0 2.5cm 0 1.0cm,
    clip
  ]{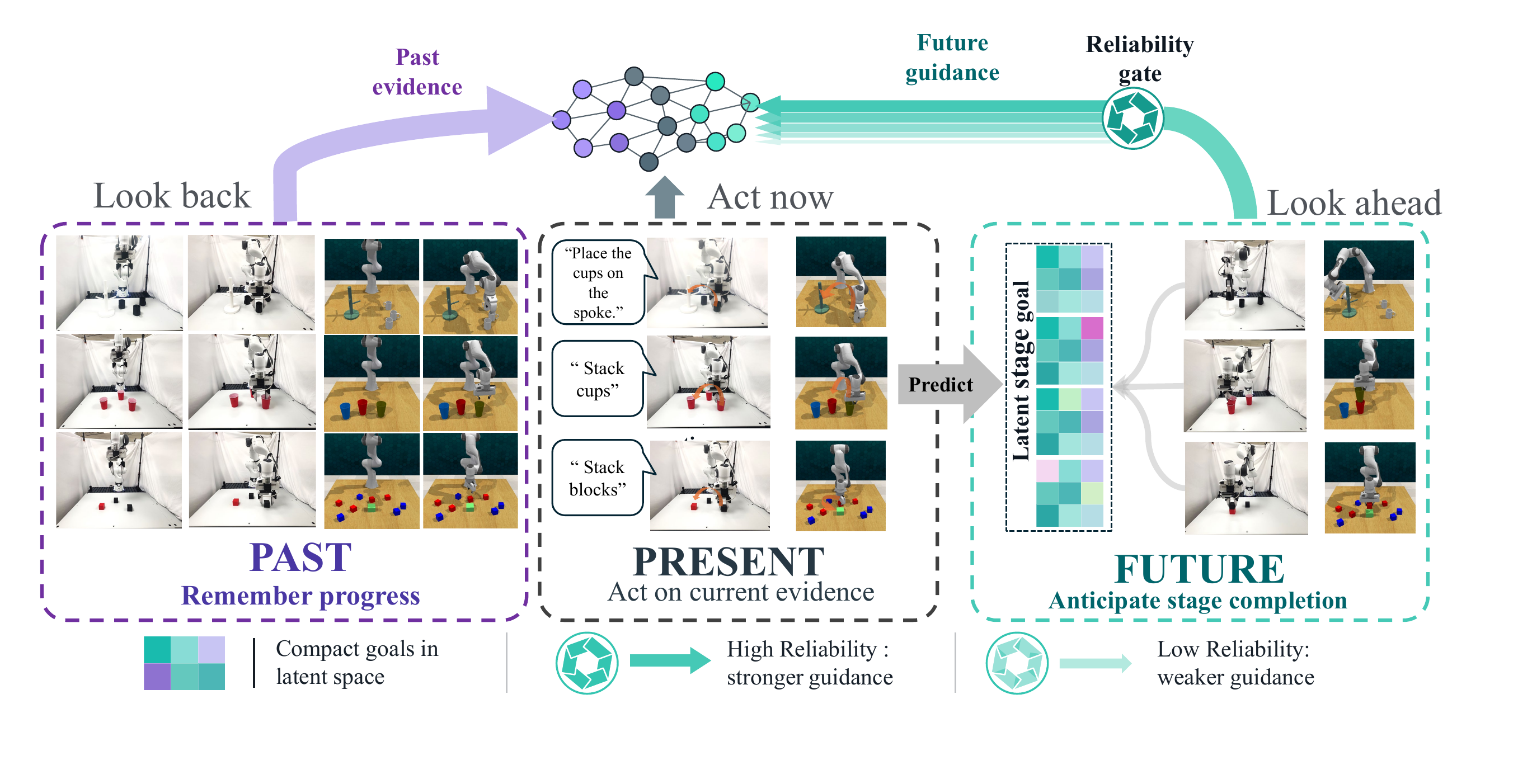}
  \vspace{-0.3cm}
  \par
  \captionof{figure}{Overview of GateWAM, which integrates past observations, present perception, and confidence-gated future goals for action generation.}
  \label{fig:teaser}
}
\makeatother

\begin{document}
\maketitle
\begingroup
  \renewcommand{\thefootnote}{\fnsymbol{footnote}}
  \footnotetext[1]{Corresponding author.}
\endgroup

\begin{abstract}
Recent vision-language-action (VLA) models leverage pretrained vision-language models (VLMs) for robotic manipulation, while emerging world-action models (WAMs) extend this paradigm by anticipating future world states to guide action prediction.
However, existing WAMs often rely on computationally expensive future video generation, while inaccurate predictions can mislead action generation and degrade manipulation performance.
To address these challenges, we introduce \method, a confidence-gated world-action framework that unifies past observations, present perception, and predicted future goals for robotic manipulation.
Rather than synthesizing future videos, \method employs a Multi-Future Prediction (MFP) module to predict multiple compact hypotheses about task-relevant stage goals, which are decoded into the policy's visual feature space.
A reliability-aware action selector uses these hypotheses and policy-derived signals to choose between a future-conditioned action and an action generated without future guidance.
By jointly incorporating historical observations, current visual information, and selected future guidance, \method enables past--present--future conditioning for goal-directed robot action prediction.
We evaluate \method on 18 RLBench manipulation tasks and include real-robot deployments.
\end{abstract}

\section{Introduction}
\label{sec:introduction}

Recent advances in vision-language-action (VLA) models have established a promising paradigm for general-purpose robotic manipulation~\cite{brohan2023rt2,kim2024openvla,black2024pi0}. By leveraging the rich visual and semantic representations of pretrained vision-language models (VLMs), VLA policies have demonstrated remarkable capabilities in understanding complex scenes, interpreting natural-language instructions, and executing diverse manipulation tasks. Despite these advances, a fundamental gap remains between \emph{understanding the observed world} and \emph{reasoning about how the world should evolve}. Most existing VLA policies primarily learn to map visual observations and language instructions to robot actions, without explicitly representing the desired future states that those actions should achieve. However, robotic manipulation is inherently a goal-directed and temporally evolving process. Successful execution requires not only perceiving the current configuration of objects, but also anticipating the outcomes of upcoming interactions. For instance, inserting an object into a narrow opening requires the robot to identify the object and its destination, reason about the desired alignment, and execute actions that progressively establish the required configuration. This motivates an important question: \emph{How can VLA policies move beyond understanding what is currently observed toward reasoning about what should happen next?}

Recent progress in world models and world-action models (WAMs) offers a promising direction by incorporating future-world prediction into robotic decision-making~\cite{hafner2023dreamerv3}. These approaches aim to inform action generation with anticipated future outcomes rather than relying exclusively on current observations. In particular, video-based approaches predict future visual observations to support planning and action generation~\cite{du2023unipi,wu2024gr1}, while recent predictive policies further exploit anticipated visual states and representations for robotic manipulation~\cite{tian2025seer,hu2025vpp}. However, several fundamental challenges remain. First, synthesizing dense future visual sequences introduces substantial computational overhead and potential prediction errors. Although predicting future states directly in the latent space of pretrained vision models offers a more efficient alternative, these representations remain inherently high-dimensional, containing numerous spatial tokens and feature channels, many of which may be redundant or irrelevant to the current manipulation objective. Predicting the entire future representation is therefore unnecessarily challenging and may introduce noise into downstream action generation. More importantly, \emph{robotic manipulation often admits multiple equally valid solutions}. For example, placing multiple cups or stacking interchangeable objects may involve different object choices, target locations, and action sequences that achieve the same task objective. Such multimodality poses challenges even for conventional VLA policies without explicit future guidance, as different valid actions may be associated with similar observations, introducing ambiguity into fine-grained action prediction. Explicit future goals can help disambiguate these choices by providing a concrete target for the next manipulation stage. However, approaches relying on a single deterministic future prediction may fail to capture multiple valid outcomes, potentially averaging incompatible solutions or introducing misleading guidance that further degrades action performance. These limitations suggest that the key challenge is not simply to predict more detailed future observations, but to \emph{learn compact, action-relevant future representations, account for multiple valid solutions, and reliably determine when future guidance should influence robot actions}.

We argue that \emph{desired future stage goals provide a compact and actionable representation of task progress}, capturing meaningful intermediate objectives without reconstructing every visual transition. However, translating these goals into actions requires understanding the temporal context of manipulation. The same desired configuration may require different actions depending on the robot's current state and previous interactions. For example, an object aligned with a target may represent an upcoming objective during approach, but an already achieved condition before insertion. This motivates a unified temporal representation: \emph{past observations reveal how the environment has evolved, present observations establish its current state, and future goals indicate how it should evolve next.} Together, these complementary perspectives provide the context needed to translate anticipated outcomes into robot actions.

\begin{figure*}[t]
\centering
\includegraphics[width=\textwidth,trim=0 65pt 0 0,clip]{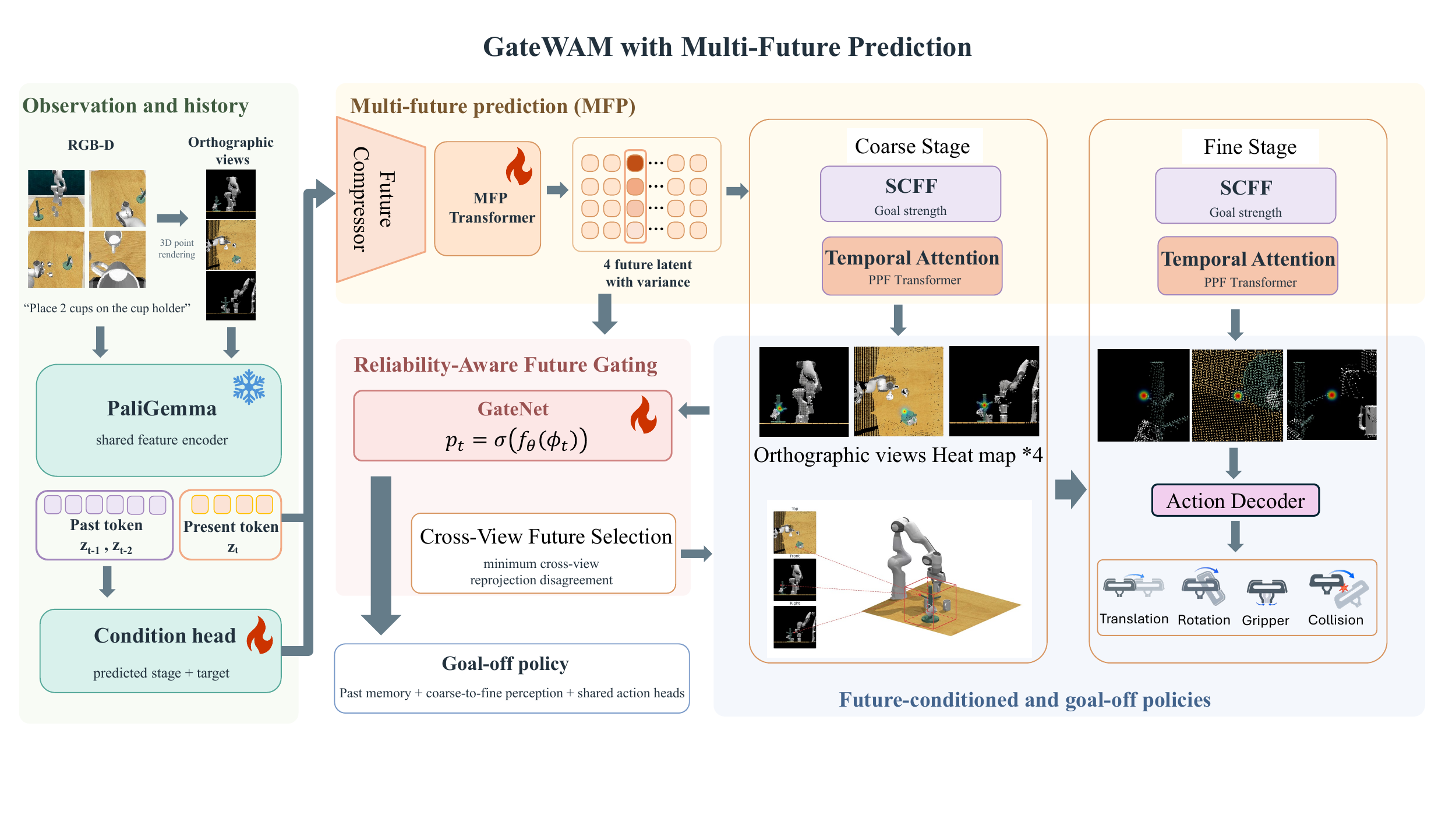}
\caption{\textbf{GateWAM with multi-future prediction and reliability-aware action selection.}
RGB-D observations and historical keyframes are encoded by a frozen PaliGemma backbone. MFP predicts $K=4$ compact future hypotheses, decoded into spatial goal features. SCFF modulates future features before past--present--future (PPF) attention in both coarse and fine stages. The coarse stage generates multi-view translation heatmaps, and minimum cross-view reprojection disagreement selects the most consistent future. GateNet uses hypothesis dispersion and coarse-stage policy signals to select between future-conditioned and goal-off coarse proposals. The selected branch undergoes fine-stage refinement to predict translation, rotation, gripper state, and collision. The compressor encoder provides training targets, while its frozen decoder reconstructs future features at inference.}
\label{fig:arch}
\end{figure*}

Motivated by these insights, we introduce \textbf{\method}, a reliability-aware past--present--future conditioning framework for vision-language-action policies (\cref{fig:arch}). Built upon the memory-augmented BridgeVLA architecture~\cite{li2025bridgevla}, GateWAM retains its frozen PaliGemma backbone and historical keyframe memory. We introduce a \textbf{Multi-Future Prediction (\mfp)} module that predicts multiple compact latent codes representing plausible future stage goals and decodes them into the policy's visual feature space. A future-selection mechanism identifies a coherent goal to guide action generation, which jointly attends to historical keyframes, current observations, and the selected future representation. To prevent unreliable predictions from degrading performance, a learned reliability gate uses prediction dispersion and policy-derived signals to select between the future-conditioned and goal-free actions. By combining compact future prediction, temporal context, and adaptive action selection, GateWAM enables future-guided manipulation without blindly relying on predicted outcomes.

We evaluate \method on 18 RLBench manipulation tasks~\cite{james2020rlbench,shridhar2022peract}, achieving 94.67\% average success compared with 91.44\% for Goal OFF and 95.19\% with oracle future goals. On GemBench and COLOSSEUM, \method achieves 52.68\%  and 66.2\% average success, respectively. Real-world experiments evaluate three manipulation tasks under varied configurations, while controlled analyses investigate multi-solution scenarios and the reliability of predicted future guidance.

The paper's contributions are summarized as follows:
\begin{itemize}
    \item \textbf{Compact multi-future prediction.} We introduce \mfp, which predicts compact latent representations of multiple plausible future stage goals, capturing alternative valid solutions without dense video generation.
    \item \textbf{Unified past--present--future conditioning.} We propose \method, integrating historical keyframes, current observations, and selected future goals through joint cross-attention for action generation.
    \item \textbf{Reliability-aware action selection.} We develop a learned gate that uses prediction dispersion and policy-derived signals to select between future-conditioned and goal-free actions, validated across RLBench, GemBench, COLOSSEUM, and real-robot tasks.
\end{itemize}

\section{Related Work}
\label{sec:related}

\noindent\textbf{3D Manipulation and Vision-Language-Action Policies.}
3D manipulation policies predict end-effector keyframes from reconstructed scenes~\cite{james2022c2farm,shridhar2022peract}. Act3D~\cite{gervet2023act3d} and 3D Diffuser Actor~\cite{ke2024diffuser} lift image features into 3D, while RVT~\cite{goyal2023rvt} and RVT-2~\cite{goyal2024rvt2} render point clouds into orthographic views for heatmap-based action prediction. Meanwhile, vision-language-action (VLA) models leverage pretrained VLMs for language-conditioned robot control~\cite{brohan2023rt2,kim2024openvla,black2024pi0}. BridgeVLA~\cite{li2025bridgevla} integrates pretrained PaliGemma representations~\cite{beyer2024paligemma} with 3D heatmap-based action prediction and extends this formulation with spatio-temporal keyframe memory. SAM2Act~\cite{fang2025sam2act} similarly incorporates historical observations. While these approaches leverage current perception and, in some cases, past observations, they do not explicitly model desired future stage goals. GateWAM extends this paradigm by integrating predicted future goals with historical memory and current observations for action generation.

\noindent\textbf{World Models and Future Prediction for Control.}
World models learn environment dynamics for planning or policy learning~\cite{hafner2023dreamerv3}, increasingly on top of pretrained visual features~\cite{zhou2025dinowm}.
In manipulation, video and image generators predict future frames that a policy or inverse-dynamics model then follows~\cite{du2023unipi,black2024susie,wu2024gr1,tian2025seer,hu2025vpp}.
These methods synthesize pixels, often several frames ahead, at a substantial computational cost.
Unlike methods that synthesize future pixels, \method predicts multiple compact representations of alternative stage-end states and decodes them into the frozen visual feature space already used by the policy.

\noindent\textbf{Goal-Conditioned and Hierarchical Policies.}
Goal-conditioned imitation conditions a policy on a desired final observation~\cite{ding2019goalcond,lynch2019play}, and hierarchical approaches decompose long-horizon tasks into subgoals produced by a planner or generative model~\cite{ajay2023hip,black2024susie}.
Feature-wise modulation~\cite{perez2018film} and cross-attention~\cite{vaswani2017attention} are the usual ways to inject such goals.
We study stage-end subgoals for 3D keyframe policies, compare residual, modulation and attention-based injection under matched controls, and add a learned confidence that decides when a predicted goal should be trusted.

\section{Method}
\label{sec:method}

GateWAM is a reliability-aware, past--present--future conditioning framework for vision-language-action policies (\Cref{fig:arch}). Given the current observation and historical keyframes, GateWAM first estimates the manipulation stage and target using a lightweight conditioning head. The visual features are then compressed into a compact latent space, where the Multi-Future Prediction (MFP) module generates $K=4$ candidate futures conditioned on the estimated stage and target. Each candidate guides the coarse-stage policy to produce multi-view action heatmaps, integrating historical context and future information through temporal attention and SCFF-based goal-strength modulation. A cross-view geometric consistency criterion selects the most coherent future by minimizing reprojection disagreement. Meanwhile, a parallel goal-off branch provides predictions without future conditioning. Based on the coarse-stage results, a learned reliability gate (GateNet) determines whether to retain the selected future or switch to goal-off conditioning. The fine-stage policy then refines the chosen coarse prediction into a complete robot action. This design separates \emph{future hypothesis selection}, which resolves ambiguity among candidate futures, from \emph{reliability-aware gating}, which determines whether future guidance should influence the final action.

\subsection{Observation and History Representation}
\label{sec:prelim}

GateWAM employs a frozen PaliGemma backbone~\cite{beyer2024paligemma} to encode current observations and historical keyframes. At decision step $t$, multi-camera RGB-D observations are fused into a colored point cloud and rendered into $V=3$ orthographic views. The shared backbone encodes these views together with the language instruction, yielding visual features $\zt\in\mathbb{R}^{3\times16\times16\times2048}$. The history memory retains an anchor keyframe and the two most recent keyframes, with unavailable entries masked. These historical features are integrated with the current observation through temporal attention in the coarse and fine stages.

Based on the current and historical features, a lightweight conditioning head estimates the manipulation stage and target $(\hat{s}_t,\hat{o}_t)$, which guide the generation of stage- and target-specific future representations in MFP. A separate frozen stage classifier provides stage probabilities $\mathbf{q}_t$ for stage-conditioned future fusion (SCFF), which controls the influence of future information in both coarse and fine stages.

\subsection{Future Supervision and Compression}
\label{sec:stages}

To supervise future prediction, each task is decomposed into typed manipulation stages and targets. For each decision, the desired future is defined as the observation at the end of the current stage, identified using simulator completion predicates. To capture multiple valid solutions, we construct counterfactual future sets for selected training tasks, while the remaining examples use demonstrated futures. All future observations are encoded by the frozen PaliGemma backbone into the same feature space as $\zt$. Simulator information is used only for training supervision.

Directly predicting full-resolution future features is challenging because current and stage-end representations share substantial visual content, obscuring subtle action-relevant changes. Our earlier full-grid predictor achieves a future cosine similarity of $0.997$, yet only $0.653$ change cosine similarity. Moreover, causal token-attribution analysis shows that the top $5\%$ of action-sensitive visual tokens account for approximately $90\%$ of the measured positive action effect, with oracle replacement recovering $92\%$ of the action-distribution gap (see \Cref{tab:dfp-full-feature,fig:dfp-token-recovery} in the supplementary material). These findings motivate compact future representations that emphasize action-relevant changes.

Accordingly, we introduce a future feature compressor that encodes each future into 64 normalized, 128-dimensional latent codes. A decoder reconstructs the future feature grid by predicting the standardized change relative to the current observation:
\begin{equation}
 \widehat{\mathbf{z}}_{g,j}
 =\zt+\boldsymbol{\mu}_{\Delta}
 +\boldsymbol{\sigma}_{\Delta}\odot
 D_\psi(\zt,\mathbf{c}_j,\hat{s}_t,\hat{o}_t).
 \label{eq:decode}
\end{equation}
Here, $\mathbf{c}_j$ denotes the compact future codes, while $\boldsymbol{\mu}_{\Delta}$ and $\boldsymbol{\sigma}_{\Delta}$ are training-set normalization statistics. The compressor is trained with reconstruction and progress-alignment losses that preserve both the direction and magnitude of future feature changes. At inference, MFP generates compact future codes, which the frozen decoder converts into candidate future representations.

\subsection{Multi-Future Prediction}
\label{sec:mfp}

Building on the compact future representation, MFP generates $K=4$ alternative hypotheses in the learned latent space, substantially reducing prediction dimensionality and enabling efficient multi-future generation. Beyond representing diverse stage outcomes, the dispersion among these hypotheses provides an informative measure of predictive disagreement, offering uncertainty-related cues for reliability-aware gating:
\begin{equation}
 \{\widehat{\mathbf{c}}_k,r_k\}_{k=1}^{K}
 =P_\theta(\zt,\mathbf{z}_{t-1},\mathbf{z}_{t-2},\hat{s}_t,\hat{o}_t).
 \label{eq:mfp}
\end{equation}
Here, $\widehat{\mathbf{c}}_k$ denotes the compact codes of the $k$-th future hypothesis, and $r_k$ is its associated score logit. The predictor uses learned hypothesis and code-slot embeddings with transformer attention over current and historical features, conditioned on the estimated stage and target. Missing historical entries are masked. The resulting latent and waypoint dispersion, together with hypothesis scores, provide complementary reliability signals to GateNet.

To capture multiple valid stage outcomes, we train MFP using a set-based objective while keeping the feature compressor and decoder frozen. Hungarian matching based on code error assigns predicted hypotheses to available target futures, avoiding arbitrary ordering of valid solutions. Matched hypotheses receive full supervision, while unmatched hypotheses are weighted according to whether the target set is complete or partially observed, encouraging diversity without overfitting to incomplete alternatives. The training objective is
\begin{equation}
 \mathcal{L}_{\mathrm{MFP}}=
 \mathcal{L}_{\mathrm{code}}+\mathcal{L}_{\mathrm{feat}}
 +0.5\mathcal{L}_{\mathrm{prog}}+0.1\mathcal{L}_{\mathrm{score}}.
 \label{eq:mfploss}
\end{equation}
The four terms supervise compact-code accuracy, decoded-feature reconstruction, progress alignment, and hypothesis scoring, respectively.

At inference, the frozen decoder in \Cref{eq:decode} reconstructs the four candidate future feature grids for coarse-stage action prediction.

\subsection{Future-Conditioned Coarse-to-Fine Action}
\label{sec:fusion}

The future hypotheses generated by MFP are incorporated into the coarse-to-fine policy through stage-conditioned future fusion (SCFF) and past--present--future (PPF) attention. SCFF first adapts each decoded future representation according to the current stage probabilities $\mathbf{q}_t$:
\begin{equation}
\widetilde{\mathbf{z}}_{g,k}
=\bigl(1+\gamma(\mathbf{q}_t)\bigr)\odot\widehat{\mathbf{z}}_{g,k}
+\beta(\mathbf{q}_t).
\label{eq:gw_scff}
\end{equation}
Here, $\gamma$ and $\beta$ produce learned channel-wise scale and shift parameters shared across spatial positions. Applied before PPF attention in both coarse and fine stages, SCFF enables stage-adaptive integration of future information.

The coarse-stage policy then fuses current observations, historical keyframes, and modulated future features through cross-attention. Specifically, current pre-memory tokens serve as queries, while anchor, historical, and future tokens form the attention context:
\begin{equation}
\begin{aligned}
 \mathbf{C}_{t,k}&=[\mathbf{m}_a;\mathbf{m}_{t-1};\mathbf{m}_{t-2};
                         \widetilde{\mathbf{z}}_{g,k}],\\
 Q&=W_q\mathrm{LN}(\zt)+P,\\
 K&=W_k\mathrm{LN}(\mathbf{C}_{t,k})+P_{\mathrm{ctx}}+S_k,\\
 V&=W_v\mathrm{LN}(\mathbf{C}_{t,k})+S_v.
\end{aligned}
\label{eq:ppf}
\end{equation}
Here, $P$ and $P_{\mathrm{ctx}}$ encode spatial positions, while $S_k$ and $S_v$ distinguish feature sources and memory slots. Unavailable historical entries are masked. A six-head attention block produces a residual update to the inherited post-memory features:
\begin{equation}
 \mathbf{x}^{(1)\prime}_{t,k}
 =\mathbf{x}^{(1)}_t+m\boldsymbol{\delta}^{(1)}_{t,k}.
 \label{eq:residual}
\end{equation}
The residual projection is zero-initialized to preserve the pretrained policy at initialization. Setting $m=0$ disables the additional PPF conditioning while retaining the inherited memory pathway and action heads.

To encourage spatially consistent feature fusion, we introduce a learnable locality bias into coarse-stage attention:
\begin{equation}
 \alpha_{ij}\propto\exp\!\left(
 \frac{\mathbf{q}_i^\top\mathbf{k}_j}{\sqrt{d_h}}
 +b_{\mathrm{src}(j)}\,\mathbf{1}[\mathrm{pos}(i)=\mathrm{pos}(j)]\right).
 \label{eq:loc}
\end{equation}
This source-specific bias favors spatially aligned tokens while allowing content-based attention to capture nonlocal dependencies. The fused features are decoded through convex upsampling into three orthographic translation heatmaps for each future hypothesis.

Given these predictions, we select the future with the strongest cross-view geometric consistency. Let $\mathbf{u}_{v,k}$ denote the heatmap peak in view $v$ under hypothesis $k$, and $\widehat{\mathbf{p}}_k$ the corresponding 3D waypoint obtained through multi-view fusion. The selected hypothesis minimizes mean reprojection disagreement:
\begin{equation}
 d_k=\frac{1}{V}\sum_{v=1}^{V}
 \|\mathbf{u}_{v,k}-\Pi_v(\widehat{\mathbf{p}}_k)\|_2,
 \qquad k^*=\arg\min_k d_k,
 \label{eq:selection}
\end{equation}
where $\Pi_v$ projects a 3D point into view $v$. This selection promotes geometrically coherent action predictions and reduces ambiguity among alternative futures.

After GateNet selects the coarse-stage proposal, the fine-stage policy re-renders the current scene and anchor around the chosen waypoint, integrates temporal and stage-conditioned features without the coarse-stage locality bias, and predicts translation, rotation, gripper state, and collision outputs.

\subsection{Reliability-Aware Future Gating}
\label{sec:reliability}

While geometric consistency selects the most coherent future hypothesis, it does not guarantee reliable action guidance. We therefore introduce GateNet, a learned reliability gate that determines whether future conditioning should be retained before fine-stage refinement. A parallel goal-off branch produces coarse predictions using the same observations, history, and policy parameters, but without future conditioning. Both branches share identical pre-decision memory and random states to ensure a matched comparison.

GateNet combines MFP hypothesis scores and latent/waypoint dispersion with cross-view geometric consistency, disagreement between future-conditioned and goal-off coarse predictions, and policy context, including stage/target confidence, robot state, and action history. These features form $\phi_t$, from which an MLP predicts the reliability of future guidance:
\begin{equation}
 p_t=\sigma\bigl(f_{\omega}(\phi_t)\bigr),\qquad
 \mathbf{b}_t=\begin{cases}
 \mathbf{b}_t^{\mathrm{on}}, & p_t\geq\tau,\\
 \mathbf{b}_t^{\mathrm{off}}, & p_t<\tau,
 \end{cases}
 \label{eq:gw_gate}
\end{equation}
where $\mathbf{b}_t^{\mathrm{on}}$ and $\mathbf{b}_t^{\mathrm{off}}$ denote the two coarse-stage proposals.
The selected branch and its state are retained for fine-stage action prediction.

GateNet is trained using helpful/harmful labels obtained from matched-state counterfactual rollouts comparing future-conditioned and goal-off continuations. Simulator information is used only for supervision, while inference relies entirely on policy-observable features. We train GateNet after freezing MFP and the action policy, following sequential adaptation of the future-conditioned policy, compressor, and MFP.

\section{Experiments}
\label{sec:experiments}

\providecommand{\hd}[1]{}
\renewcommand{\hd}[1]{%
  \begin{tabular}[c]{@{}c@{}}
    #1
  \end{tabular}%
}
\providecommand{\std}[1]{\ensuremath{\pm #1}}

\begin{table*}[t]
\centering

\caption{\textbf{Results on the 18 RLBench tasks.}
\textbf{GateWAM-B + GT$^\dagger$} uses oracle stage, target, and expert future goals.
\textbf{MFP $K{=}4$ + Gate} selects among four predicted futures with reliability-aware gating, while \textbf{MFP $K{=}4$ Only} omits the gate.
\textbf{Goal OFF} disables future-goal conditioning.
Average ranks are computed across 12 methods over 18 tasks, with ties averaged. Bold indicates the highest task success rate (including ties).}

\label{tab:rlbench_selected}

\setlength{\tabcolsep}{3.5pt}
\renewcommand{\arraystretch}{1.06}
\setlength{\aboverulesep}{0pt}
\setlength{\belowrulesep}{0pt}

\resizebox{\textwidth}{!}{%
\begin{tabular}{lcccccccccc}

\toprule
\rowcolor{blue!7}
\hd{\textbf{Method}}
& \hd{\textbf{Avg.}\\\textbf{SR (\%)\,$\uparrow$}}
& \hd{\textbf{Avg.}\\\textbf{Rank\,$\downarrow$}}
& \hd{\textbf{Close}\\\textbf{Jar}}
& \hd{\textbf{Drag}\\\textbf{Stick}}
& \hd{\textbf{Insert}\\\textbf{Peg}}
& \hd{\textbf{Meat off}\\\textbf{Grill}}
& \hd{\textbf{Open}\\\textbf{Drawer}}
& \hd{\textbf{Place}\\\textbf{Cups}}
& \hd{\textbf{Place}\\\textbf{Wine}}
& \hd{\textbf{Push}\\\textbf{Buttons}} \\
\midrule

PerAct~\cite{shridhar2022peract}
& 49.4 & 11.67 & 55.2\std{4.7} & 89.6\std{4.1}
& 5.6\std{4.1} & 70.4\std{2.0} & 88.0\std{5.7}
& 2.4\std{3.2} & 44.8\std{7.8} & 92.8\std{3.0} \\

Act3D~\cite{gervet2023act3d}
& 65.0 & 9.78 & 92.0 & 92.0 & 27.0 & 94.0
& 93.0 & 3.0 & 80.0 & 99.0 \\

RVT~\cite{goyal2023rvt}
& 62.9 & 10.03 & 52.0\std{2.5} & 99.2\std{1.6}
& 11.2\std{3.0} & 88.0\std{2.5} & 71.2\std{6.9}
& 4.0\std{2.5} & 91.0\std{5.2}
& \textbf{100.0}\std{0.0} \\

3D Diffuser Actor~\cite{ke2024diffuser}
& 81.3 & 7.64 & 96.0\std{2.5}
& \textbf{100.0}\std{0.0}
& 65.6\std{4.1} & 96.8\std{1.6} & 89.6\std{4.1}
& 24.0\std{7.6} & 93.6\std{4.8} & 98.4\std{2.0} \\

RVT-2~\cite{goyal2024rvt2}
& 81.4 & 7.19 & \textbf{100.0}\std{0.0}
& 99.0\std{1.7} & 40.0\std{0.0} & 99.0\std{1.7}
& 74.0\std{11.8} & 38.0\std{4.5}
& 95.0\std{3.3} & \textbf{100.0}\std{0.0} \\

SAM2Act~\cite{fang2025sam2act}
& 86.8 & 6.86 & 99.0\std{2.0} & 99.0\std{2.0}
& 84.0\std{5.7} & 98.0\std{2.3} & 83.0\std{6.0}
& 47.0\std{6.0} & 93.0\std{3.8}
& \textbf{100.0}\std{0.0} \\

BridgeVLA~\cite{li2025bridgevla}
& 88.2 & 6.36 & \textbf{100.0}\std{0.0}
& \textbf{100.0}\std{0.0} & 88.0\std{2.8}
& \textbf{100.0}\std{0.0}
& \textbf{100.0}\std{0.0}
& 58.4\std{10.0} & 88.0\std{2.8} & 98.4\std{2.2} \\

ActiveVLA~\cite{activevla}
& 91.8 & 3.89 & \textbf{100.0}\std{0.0}
& \textbf{100.0}\std{0.0} & 92.4\std{1.9}
& \textbf{100.0}\std{0.0}
& \textbf{100.0}\std{0.0}
& 65.6\std{3.2} & 96.2\std{1.4}
& \textbf{100.0}\std{0.0} \\

\midrule
GateWAM-B + GT$^{\dagger}$ (ours)
& \textbf{95.19} & 2.94
& \textbf{100.0}\std{0.0}
& \textbf{100.0}\std{0.0}
& 90.7\std{2.3}
& \textbf{100.0}\std{0.0}
& 98.7\std{2.3}
& \textbf{92.0}\std{4.0}
& \textbf{100.0}\std{0.0}
& \textbf{100.0}\std{0.0} \\

MFP K=4 + Gate (ours)
& 94.67 & \textbf{2.67}
& \textbf{100.0}\std{0.0}
& \textbf{100.0}\std{0.0}
& \textbf{96.0}\std{6.9}
& \textbf{100.0}\std{0.0}
& \textbf{100.0}\std{0.0}
& 88.0\std{4.0}
& \textbf{100.0}\std{0.0}
& \textbf{100.0}\std{0.0} \\

MFP K=4 Only (ours)
& 92.44 & 4.50
& \textbf{100.0}\std{0.0}
& \textbf{100.0}\std{0.0}
& 92.0\std{0.0}
& \textbf{100.0}\std{0.0}
& \textbf{100.0}\std{0.0}
& 88.0\std{5.7}
& \textbf{100.0}\std{0.0}
& \textbf{100.0}\std{0.0} \\

Goal OFF (ours)
& 91.44 & 4.47
& \textbf{100.0}\std{0.0}
& \textbf{100.0}\std{0.0}
& 90.0\std{2.8}
& \textbf{100.0}\std{0.0}
& 98.0\std{2.8}
& 88.0\std{5.7}
& \textbf{100.0}\std{0.0}
& \textbf{100.0}\std{0.0} \\

\midrule
\rowcolor{blue!7}
\hd{\textbf{Method}}
& \hd{\textbf{Put in}\\\textbf{Cupboard}}
& \hd{\textbf{Put in}\\\textbf{Drawer}}
& \hd{\textbf{Put in}\\\textbf{Safe}}
& \hd{\textbf{Screw}\\\textbf{Bulb}}
& \hd{\textbf{Slide}\\\textbf{Block}}
& \hd{\textbf{Sort}\\\textbf{Shape}}
& \hd{\textbf{Stack}\\\textbf{Blocks}}
& \hd{\textbf{Stack}\\\textbf{Cups}}
& \hd{\textbf{Sweep to}\\\textbf{Dustpan}}
& \hd{\textbf{Turn}\\\textbf{Tap}} \\
\midrule

PerAct~\cite{shridhar2022peract}
& 28.0\std{4.4} & 51.2\std{4.7} & 84.0\std{3.6}
& 17.6\std{2.0} & 74.0\std{13.0} & 16.8\std{4.7}
& 26.4\std{3.2} & 2.4\std{2.0} & 52.0\std{0.0}
& 88.0\std{4.4} \\

Act3D~\cite{gervet2023act3d}
& 51.0 & 90.0 & 95.0 & 47.0 & 93.0
& 8.0 & 12.0 & 9.0 & 92.0 & 94.0 \\

RVT~\cite{goyal2023rvt}
& 49.6\std{3.2} & 88.0\std{5.7} & 91.2\std{3.0}
& 48.0\std{5.7} & 81.6\std{5.4} & 36.0\std{2.5}
& 28.8\std{3.9} & 26.4\std{8.2} & 72.0\std{0.0}
& 93.6\std{4.1} \\

3D Diffuser Actor~\cite{ke2024diffuser}
& 85.6\std{4.1} & 96.0\std{3.6} & 97.6\std{2.0}
& 82.4\std{2.0} & 97.6\std{3.2} & 44.0\std{4.4}
& 68.3\std{3.3} & 47.2\std{8.5} & 84.0\std{4.4}
& 99.2\std{1.6} \\

RVT-2~\cite{goyal2024rvt2}
& 66.0\std{4.5} & 96.0\std{0.0} & 96.0\std{2.8}
& 88.0\std{4.9} & 92.0\std{2.8} & 35.0\std{7.1}
& 80.0\std{2.8} & 69.0\std{5.9}
& \textbf{100.0}\std{0.0} & 99.0\std{1.7} \\

SAM2Act~\cite{fang2025sam2act}
& 75.0\std{3.8} & 99.0\std{2.0} & 98.0\std{2.3}
& 89.0\std{2.0} & 86.0\std{4.0} & 64.0\std{4.6}
& 76.0\std{8.6} & 78.0\std{4.0} & 99.0\std{2.0}
& 96.0\std{5.7} \\

BridgeVLA~\cite{li2025bridgevla}
& 73.6\std{4.6} & 99.2\std{1.8} & 99.2\std{1.8}
& 87.2\std{6.6} & 96.0\std{2.8} & 60.8\std{7.7}
& 76.8\std{8.7} & 81.6\std{5.6} & 87.2\std{1.8}
& 92.8\std{3.3} \\

ActiveVLA~\cite{activevla}
& 87.4\std{3.4} & 99.5\std{2.1} & 99.4\std{1.6}
& 89.3\std{5.4} & 98.5\std{3.7} & 63.3\std{5.3}
& 82.2\std{4.7} & 84.8\std{2.1}
& \textbf{100.0}\std{0.0} & 95.3\std{2.8} \\

\midrule
GateWAM-B + GT$^{\dagger}$ (ours)
& \textbf{88.0}\std{0.0}
& \textbf{100.0}\std{0.0}
& 98.7\std{2.3}
& \textbf{92.0}\std{4.0}
& \textbf{100.0}\std{0.0}
& \textbf{89.3}\std{2.3}
& \textbf{86.7}\std{2.3}
& \textbf{88.0}\std{4.0}
& 92.0\std{0.0}
& 97.3\std{2.3} \\

MFP K=4 + Gate (ours)
& \textbf{88.0}\std{6.9}
& \textbf{100.0}\std{0.0}
& \textbf{100.0}\std{0.0}
& \textbf{92.0}\std{4.0}
& \textbf{100.0}\std{0.0}
& 80.0\std{4.0}
& 84.0\std{4.0}
& \textbf{88.0}\std{6.9}
& 88.0\std{0.0}
& \textbf{100.0}\std{0.0} \\

MFP K=4 Only (ours)
& 86.0\std{2.8}
& 98.0\std{2.8}
& \textbf{100.0}\std{0.0}
& 88.0\std{0.0}
& 98.0\std{2.8}
& 76.0\std{5.7}
& 86.0\std{2.8}
& 74.0\std{2.8}
& 84.0\std{0.0}
& 94.0\std{2.8} \\

Goal OFF (ours)
& 68.0\std{0.0}
& \textbf{100.0}\std{0.0}
& \textbf{100.0}\std{0.0}
& 90.0\std{2.8}
& 98.0\std{2.8}
& 88.0\std{0.0}
& 82.0\std{2.8}
& 80.0\std{0.0}
& 68.0\std{0.0}
& 96.0\std{5.7} \\

\bottomrule
\end{tabular}%
}
\end{table*}

We evaluate GateWAM through extensive simulation experiments and real-world robotic manipulation. Our experiments investigate four key aspects: (1) manipulation performance compared with existing methods, (2) the effectiveness of future-goal conditioning, (3) the contribution of multi-future prediction and reliability-aware gating, and (4) the applicability of the proposed framework to physical robotic systems. Additional implementation details and diagnostic analyses are provided in the supplementary material.

\subsection{Experimental Setup}
\label{sec:exp-setup}

\noindent\textbf{Simulation Benchmark.}
We conduct simulation experiments on the widely adopted 18-task RLBench benchmark~\cite{james2020rlbench}, following the task selection of PerAct~\cite{shridhar2022peract}. Built on CoppeliaSim, RLBench features a Franka Panda manipulator equipped with a parallel-jaw gripper and four calibrated RGB-D cameras positioned at the front, left shoulder, right shoulder, and wrist. The benchmark covers diverse manipulation challenges, including non-prehensile interactions, multi-object pick-and-place, and precision insertion, requiring spatial understanding and multi-stage action planning. Following prior work, we use 100 expert demonstrations per task for training.

\noindent\textbf{Evaluation Protocol.}
We assess manipulation performance using the task success rate (SR), determined by RLBench's predefined success conditions. Each evaluation repeat consists of 25 held-out test episodes per task, covering all 18 tasks. For our controlled comparisons, policies are evaluated from identical initial states restored from stored test demonstrations to ensure consistent evaluation conditions. RVT-2-based policies are limited to 25 action decisions per episode, while BridgeVLA-based policies follow the evaluation budgets of their released implementations. We report task-wise success rates and the average success rate across all tasks.

\noindent\textbf{Baselines.}
We compare GateWAM with representative robotic manipulation methods spanning image-based behavioral cloning, 3D keyframe prediction, and vision-language-action learning. These include PerAct, HiveFormer, PolarNet, Act3D, 3D Diffuser Actor, RVT, RVT-2, BridgeVLA, and ActiveVLA. Published baseline results are adopted from their corresponding reports, while our GateWAM variants are evaluated under matched conditions. We further compare goal-free, predicted-future, and oracle-future configurations to investigate the benefits and limitations of future-goal conditioning, multi-future prediction, and adaptive reliability gating.

\noindent\textbf{Real-World Setup.}
We further investigate GateWAM on a physical Franka Research 3 (FR3) robotic manipulator equipped with three Intel RealSense RGB-D cameras. Unlike the four-camera configuration used in RLBench, our real-world platform integrates observations from three cameras to reconstruct a more complete 3D representation of the workspace. The complementary viewpoints provide additional geometric information and reduce the effects of occlusion, supporting more reliable spatial perception during manipulation. This setup enables us to examine the applicability of future-conditioned action prediction and reliability-aware gating in real-world manipulation scenarios.

\subsection{Main results}
\label{sec:exp-main}

\begin{figure*}
    \centering
    \includegraphics[width=0.95\linewidth]{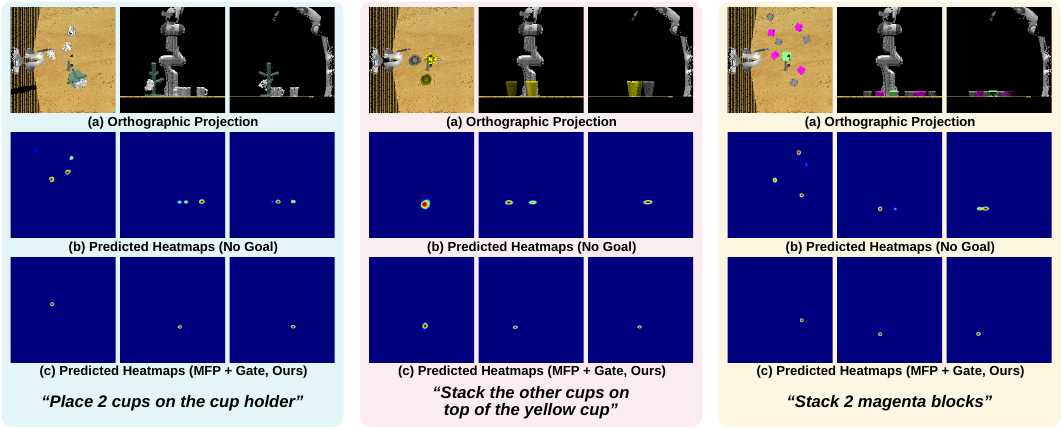}
    \caption{Representative multi-solution tasks visualized as heatmaps.}
    \label{fig:multisolution_heatmap}
\end{figure*}

\noindent\textbf{Results on RLBench.}
\Cref{tab:rlbench_selected} compares GateWAM with published baselines and goal-conditioning ablations on 18 RLBench tasks. MFP $K{=}4$ + Gate achieves 94.67\% success, surpassing MFP $K{=}4$ Only at 92.44\% and Goal OFF at 91.44\%, while approaching the oracle upper bound of 95.19\%. Notably, on the multi-solution Place Cups task, GateWAM achieves 88.0\% success, substantially outperforming ActiveVLA at 65.6\% and BridgeVLA at 58.4\%. As shown in \Cref{fig:multisolution_heatmap}, MFP produces sharper, more consistent action heatmaps across multi-solution tasks, concentrating predictions on a single feasible target rather than multiple competing alternatives. These results highlight the effectiveness of future guidance in reducing action ambiguity and enabling more decisive manipulation.

\noindent\textbf{Results on COLOSSEUM.}
\Cref{tab:colosseum} compares GateWAM with published baselines across 14 visual perturbation settings. GateWAM achieves the highest average success rate of 66.2\%, surpassing ActiveVLA at 65.9\% and BridgeVLA at 64.0\%, and ranks first in 7 of 14 settings. Notably, GateWAM substantially outperforms ActiveVLA under combined perturbations at 34.1\% versus 21.4\% and distractor variations at 63.6\% versus 54.3\%, demonstrating robustness to challenging visual variations.

\providecommand{\hd}[1]{}
\renewcommand{\hd}[1]{%
  \begin{tabular}[c]{@{}c@{}}
    #1
  \end{tabular}%
}
\providecommand{\std}[1]{\ensuremath{\pm #1}}

\begin{table*}[t]
\centering
\caption{\textbf{Results on COLOSSEUM.}
Success rates (\%) across 14 generalization settings~\cite{pumacay2024colosseum}.
Existing baseline results are reproduced from BridgeVLA~\cite{li2025bridgevla}, Table~2; ActiveVLA results are from~\cite{activevla}.
GateWAM results are reported as mean $\pm$ standard deviation over three complete runs.
Avg.\ Rank is computed across the eight compared methods (lower is better); best reported means are bold.}
\label{tab:colosseum}

\setlength{\tabcolsep}{4pt}
\renewcommand{\arraystretch}{1.06}
\setlength{\aboverulesep}{0pt}
\setlength{\belowrulesep}{0pt}

\resizebox{\textwidth}{!}{%
\begin{tabular}{lcccccccc}
\toprule

\rowcolor{blue!7}
\hd{\textbf{Method}}
& \hd{\textbf{Avg.}\\\textbf{SR (\%)\,$\uparrow$}}
& \hd{\textbf{Avg.}\\\textbf{Rank\,$\downarrow$}}
& \hd{\textbf{All}\\\textbf{Perturbations}}
& \hd{\textbf{MO-COLOR}}
& \hd{\textbf{RO-COLOR}}
& \hd{\textbf{MO-TEXTURE}}
& \hd{\textbf{RO-TEXTURE}}
& \hd{\textbf{MO-SIZE}} \\
\midrule

R3M-MLP~\cite{nair2022r3m}
& 0.8 & 7.86 & 0.6 & 0.5 & 0.0 & 0.0 & 0.0 & 1.8 \\

MVP-MLP~\cite{xiao2022masked}
& 1.6 & 7.14 & 0.8 & 1.2 & 0.0 & 0.4 & 0.0 & 4.44 \\

PerAct~\cite{shridhar2022peract}
& 27.9 & 5.71 & 7.2 & 24.0 & 29.2 & 28.8 & 17.71 & 35.6 \\

RVT~\cite{goyal2023rvt}
& 35.4 & 5.29 & 6.4 & 26.0 & 31.3 & 44.8 & 41.1 & 35.3 \\

RVT-2~\cite{goyal2024rvt2}
& 56.7 & 3.86
& 15.6\std{0.8}
& 53.0\std{0.9}
& 54.6\std{0.6}
& 59.7\std{0.7}
& 56.7\std{1.4}
& 60.9\std{0.9} \\

BridgeVLA~\cite{li2025bridgevla}
& 64.0 & 2.57
& 18.7\std{2.2}
& 60.5\std{1.1}
& 63.8\std{0.1}
& 63.5\std{1.5}
& 68.4\std{3.3}
& 69.3\std{1.0} \\

ActiveVLA~\cite{activevla}
& 65.9 & \textbf{1.57}
& 21.4\std{1.8}
& 64.2\std{1.5}
& 64.4\std{1.2}
& 65.7\std{2.1}
& \textbf{69.3}\std{3.6}
& \textbf{72.4}\std{0.8} \\

\midrule
GateWAM (ours)
& \textbf{66.2}\std{0.2}
& 2.00
& \textbf{34.1}\std{0.7}
& \textbf{69.9}\std{1.3}
& \textbf{64.7}\std{3.4}
& \textbf{66.1}\std{0.2}
& 67.6\std{2.2}
& 65.1\std{1.1} \\

\midrule

\rowcolor{blue!7}
\hd{\textbf{Method}}
& \hd{\textbf{RO-SIZE}}
& \hd{\textbf{Light}\\\textbf{Color}}
& \hd{\textbf{Table}\\\textbf{Color}}
& \hd{\textbf{Table}\\\textbf{Texture}}
& \hd{\textbf{Distractor}}
& \hd{\textbf{Background}\\\textbf{Texture}}
& \hd{\textbf{RLBench}}
& \hd{\textbf{Camera}\\\textbf{Pose}} \\
\midrule

R3M-MLP~\cite{nair2022r3m}
& 0.0 & 1.0 & 1.4 & 0.2 & 1.6 & 1.2 & 2.0 & 0.8 \\

MVP-MLP~\cite{xiao2022masked}
& 0.0 & 1.6 & 1.6 & 1.0 & 3.8 & 2.2 & 2.0 & 2.6 \\

PerAct~\cite{shridhar2022peract}
& 29.3 & 29.1 & 30.4 & 23.2 & 27.1 & 33.5 & 39.4 & 36.3 \\

RVT~\cite{goyal2023rvt}
& 40.5 & 34.0 & 30.0 & 45.2 & 18.8 & 46.4 & 53.4 & 42.2 \\

RVT-2~\cite{goyal2024rvt2}
& 53.4\std{1.5}
& 58.0\std{1.1}
& 62.6\std{0.9}
& 56.6\std{0.9}
& 60.8\std{0.5}
& 68.7\std{1.1}
& 68.8\std{1.3}
& 64.4\std{0.5} \\

BridgeVLA~\cite{li2025bridgevla}
& 61.7\std{0.8}
& 69.7\std{1.2}
& 75.7\std{0.9}
& 71.3\std{0.7}
& 51.8\std{1.5}
& 74.8\std{1.0}
& 73.1\std{0.2}
& 73.8\std{0.3} \\

ActiveVLA~\cite{activevla}
& 64.4\std{1.3}
& 70.4\std{1.4}
& \textbf{78.3}\std{1.1}
& \textbf{72.5}\std{0.9}
& 54.3\std{1.2}
& \textbf{75.2}\std{0.6}
& \textbf{74.4}\std{0.6}
& \textbf{76.3}\std{1.1} \\

\midrule
GateWAM (ours)
& \textbf{67.5}\std{4.3}
& \textbf{71.3}\std{1.3}
& 73.5\std{0.7}
& 70.3\std{1.0}
& \textbf{63.6}\std{1.7}
& 72.3\std{2.4}
& 70.3\std{0.7}
& 70.2\std{0.7} \\

\bottomrule
\end{tabular}}
\end{table*}

\noindent\textbf{Results on GemBench.}
As shown in \Cref{tab:gembench}, GateWAM achieves the highest average success rate of 52.68\% across four generalization levels, surpassing ActiveVLA at 51.3\% and BridgeVLA at 50.0\%. GateWAM leads on L2 novel rigid-object generalization at 72.14\%, improving over ActiveVLA by 5.84 points, and on L4 long-horizon tasks at 4.58\%, compared with 1.2\% for ActiveVLA and 0.0\% for BridgeVLA. It also maintains competitive performance on L1 at 91.61\% and L3 at 42.38\%, demonstrating generalization across diverse manipulation settings.

\providecommand{\hd}[1]{\shortstack{#1}}
\providecommand{\std}[1]{\ensuremath{\pm #1}}

\begin{table}[t]
\centering
\caption{\textbf{Results on GemBench.}
Success rates (\%) across four generalization levels~\cite{garcia2025gembench}.
Published baseline results are reproduced from~\cite{li2025bridgevla}, Table~XI; ActiveVLA results are from~\cite{activevla}.
Avg. SR is the arithmetic mean across four levels.
Best reported means are bold.}
\label{tab:gembench}
\setlength{\tabcolsep}{3pt}
\renewcommand{\arraystretch}{1.08}
\setlength{\aboverulesep}{0pt}
\setlength{\belowrulesep}{0pt}
\resizebox{\columnwidth}{!}{%
\begin{tabular}{lccccc}
\toprule
\rowcolor{blue!7}
\textbf{Method} & \hd{\textbf{Avg.}\\\textbf{SR (\%)\,$\uparrow$}}
       & \hd{\textbf{L1}\\\textbf{Placement}}
       & \hd{\textbf{L2}\\\textbf{Rigid}}
       & \hd{\textbf{L3}\\\textbf{Articulated}}
       & \hd{\textbf{L4}\\\textbf{Long-Horizon}} \\
\midrule
Hiveformer~\cite{guhur2023hiveformer}
& 30.4 & 60.3\std{1.5} & 26.1\std{1.4} & 35.1\std{1.7} & 0.0\std{0.0} \\
PolarNet~\cite{chen2023polarnet}
& 38.4 & 77.7\std{0.9} & 37.1\std{1.4} & 38.5\std{1.7} & 0.1\std{0.2} \\
3D Diffuser Actor~\cite{ke2024diffuser}
& 43.1 & 91.9\std{0.8} & 43.4\std{2.8} & 37.0\std{2.2} & 0.0\std{0.0} \\
RVT-2~\cite{goyal2024rvt2}
& 44.0 & 89.1\std{0.8} & 51.0\std{2.3} & 36.0\std{2.2} & 0.0\std{0.0} \\
3D-LOTUS~\cite{garcia2025gembench}
& 45.7 & \textbf{94.3}\std{1.4} & 49.9\std{2.2} & 38.1\std{1.1} & 0.3\std{0.3} \\
3D-LOTUS++~\cite{garcia2025gembench}
& 48.0 & 68.7\std{0.6} & 64.5\std{0.9} & 41.5\std{1.8} & \textbf{17.4}\std{0.4} \\
BridgeVLA~\cite{li2025bridgevla}
& 50.0 & 91.1\std{1.1} & 65.0\std{1.3} & 43.8\std{1.2} & 0.0\std{0.0} \\
ActiveVLA~\cite{activevla}
& 51.3 & 92.4 & 66.3 & \textbf{45.1} & 1.2 \\
\midrule
\textbf{GateWAM (ours)}
& \textbf{52.68}
& 91.61\std{0.95}
& \textbf{72.14}\std{1.46}
& 42.38\std{1.07}
& 4.58\std{0.39} \\
\bottomrule
\end{tabular}}
\end{table}

\subsection{Real-robot deployment}
\label{sec:exp-real}

\begin{figure}[t]
    \centering
    \includegraphics[width=\linewidth]{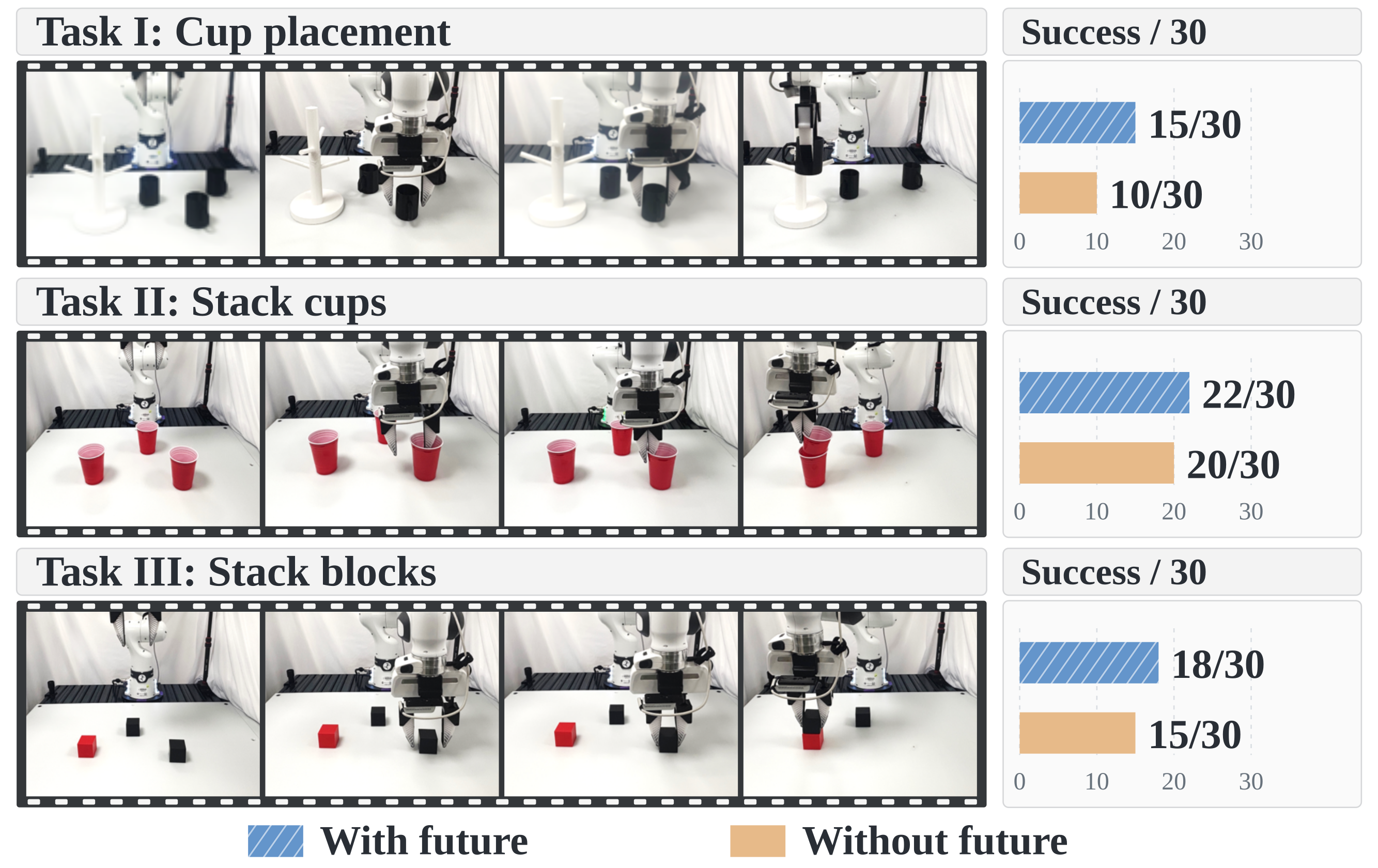}
    \caption{Real-robot task sequences and success counts with and without future conditioning over 30 trials per task.}
    \label{fig:real_deploy}
\end{figure}

We evaluate GateWAM on block stacking in both color orders, cup placement, and cup stacking. GateWAM selects geometrically consistent future hypotheses and uses a reliability gate to switch between future-conditioned and goal-off actions. Figure~\ref{fig:real_deploy} shows representative task sequences and success rates with and without future conditioning. Additional comparisons are provided in the supplementary material.

\section{Conclusion}
\label{sec:conclusion}

We presented GateWAM, a reliability-aware Past--Present--Future framework for robotic manipulation. GateWAM introduces compact Multi-Future Prediction to model diverse future hypotheses and a learned reliability network, GateNet, to adaptively control their influence on action prediction. By integrating historical context, current observations, and reliability-aware future guidance, GateWAM addresses ambiguity in multi-solution tasks while suppressing unreliable predictions. On 18 RLBench tasks, GateWAM achieves 94.67\% success, outperforming its ungated counterpart at 92.44\% and goal-free baseline at 91.44\%. Beyond RLBench, GateWAM achieves 66.2\% average success on COLOSSEUM, with further evaluations on GemBench and real-world robotic manipulation. These findings demonstrate the effectiveness of combining diverse future prediction with adaptive reliability gating for robust and generalizable robotic manipulation.

\section*{LLM Usage Statement}
OpenAI's ChatGPT assists with grammar checking and draft formulation. OpenAI's Codex assists with QA pair building, coding, and benchmark evaluation. Claude Code assisted with software build coding, image structuring, and dataset structure build

{
    \small
    \bibliographystyle{ieeenat_fullname}
    \bibliography{main}
}

\clearpage
\hypersetup{pageanchor=false}
\setcounter{page}{1}
\maketitlesupplementary
\setcounter{section}{0}
\setcounter{subsection}{0}
\setcounter{subsubsection}{0}
\renewcommand{\theHsection}{supp.\arabic{section}}
\renewcommand{\theHsubsection}{supp.\arabic{section}.\arabic{subsection}}
\renewcommand{\theHsubsubsection}{supp.\arabic{section}.\arabic{subsection}.\arabic{subsubsection}}

\newsavebox{\gatewamtablebox}
\providecommand{\gatewamfit}[2]{%
  \sbox{\gatewamtablebox}{#2}%
  \ifdim\wd\gatewamtablebox>#1%
    \resizebox{#1}{!}{\usebox{\gatewamtablebox}}%
  \else
    \usebox{\gatewamtablebox}%
  \fi
}

\section{Real-Robot Deployment Experience}
\label{sec:supp-real}

\begin{center}
\includegraphics[width=\columnwidth]{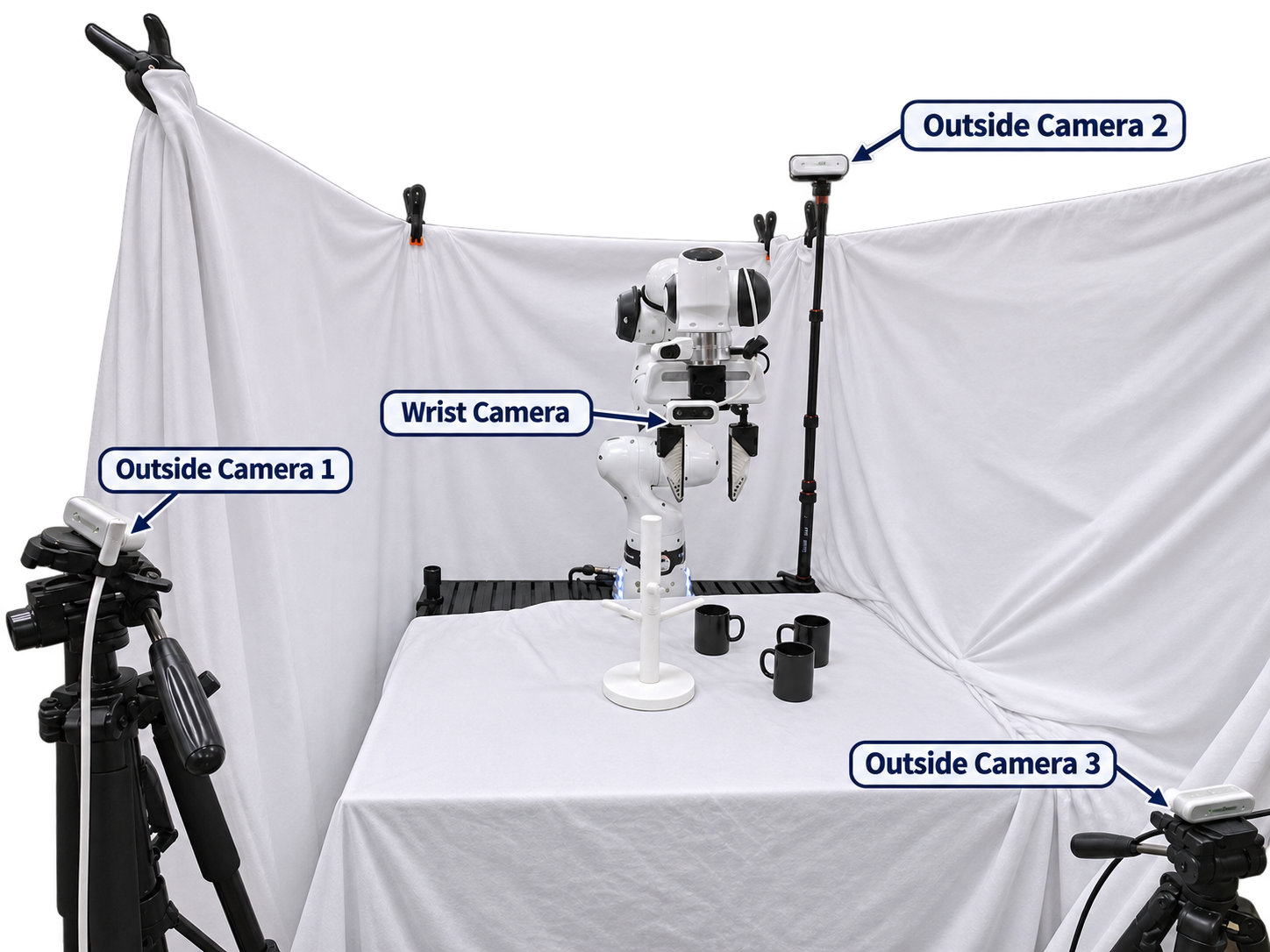}
\captionof{figure}{\textbf{Real-robot setup.} The wrist camera and three outside cameras observe the tabletop manipulation workspace.}
\label{fig:setup}
\end{center}

The physical-robot setup is shown in \cref{fig:setup}. Three external RGB-D cameras provide multi-view
observations for policy inference and 3D scene
reconstruction, while an additional wrist-mounted
camera is installed on the robot. During demonstration
collection, we annotate keyframes and stage-end goals
to supervise action learning and future prediction.

For block stacking, the scene contains one red block
and two visually identical black blocks. We evaluate
both color-specific stacking directions described in
the main paper. In particular, stacking a black block
on the red block tests whether the policy follows
the color-specific relation; either black block is
a valid first pick, so the task has multiple valid
solutions.

For cup placement, the scene contains three identical
cups, and any cup can be selected for a valid
placement. For cup stacking, the three cups are also
identical, so object identities can be interchanged
while satisfying the stacking goal. These
configurations provide multiple valid choices rather
than a single required object sequence.

The quantitative evaluation is organized into three
task families: block stacking, cup placement, and cup
stacking.  Additional qualitative executions with
different object counts and arrangements are presented
in \Cref{sec:supp-vis_real}

\subsection{Real-Robot Training}
\label{sec:supp-real-training}

For real-robot deployment, we adapt the pretrained
policy using demonstrations with annotated keyframes
and stage-end goals. The action heads and LoRA
adapters in PaliGemma are fine-tuned on real-world
observations. The future compressor and MFP are
adapted using annotated stage-end observations,
enabling compact future prediction in the physical
workspace.

\subsection{Deployment Results}
\label{sec:supp-real-results}

For a fair comparison, we adapt RVT-2 and BridgeVLA
to our three-external-camera setup, fusing their
point-cloud observations to improve 3D scene
reconstruction and provide more comprehensive visual
coverage. All compared methods therefore receive
the same multi-view observations.

Each task family is evaluated over 30 test episodes,
with results reported in \Cref{tab:supp-real-results}.
Representative executions are visualized in
\Cref{fig:supp-real-keyframes}, with additional execution
videos provided in the supplementary materials.

\providecommand{\hd}[1]{\shortstack{#1}}
\providecommand{\std}[1]{\ensuremath{\pm #1}}

\begin{table}[t]
\centering
\caption{\textbf{Real-robot deployment results.}
Success rates (\%) over 30 trials per task.
Avg. SR is the arithmetic mean across three tasks.
Best results are bold.}
\label{tab:supp-real-results}
\footnotesize
\setlength{\tabcolsep}{3pt}
\renewcommand{\arraystretch}{1.08}
\setlength{\aboverulesep}{0pt}
\setlength{\belowrulesep}{0pt}
\gatewamfit{\columnwidth}{%
\begin{tabular}{lcccc}
\toprule
\rowcolor{blue!7}
\textbf{Method}
& \hd{\textbf{Avg.}\\\textbf{SR (\%)\,$\uparrow$}}
& \hd{\textbf{Place}\\\textbf{Cups}}
& \hd{\textbf{Stack}\\\textbf{Cups}}
& \hd{\textbf{Stack}\\\textbf{Blocks}} \\
\midrule
RVT-2~\cite{goyal2024rvt2}
& 33.3 & 23.3 & 40.0 & 36.7 \\
BridgeVLA~\cite{li2025bridgevla}
& 40.0 & 30.0 & 46.7 & 43.3 \\
\midrule
GateWAM (Goal OFF)
& 50.0 & 33.3 & 66.7 & 50.0 \\
\textbf{GateWAM (MFP + Gate)}
& \textbf{61.1}
& \textbf{50.0}
& \textbf{73.3}
& \textbf{60.0} \\
\bottomrule
\end{tabular}}
\end{table}

\section{Additional Ablation Results}

\subsection{Effect of the Number of Future Hypotheses}

 \cref{tab:supp-mfp-k} compares MFP with and without reliability-aware
gating for different numbers of predicted future
hypotheses on the 18-task RLBench benchmark.
Both configurations achieve their highest average
success rate at $K=4$, motivating our choice of
four future hypotheses.

\begin{table}[t]
\centering
\caption{\textbf{Effect of the number of predicted
future hypotheses.}
Average success rates (\%) on the 18-task RLBench
benchmark with and without reliability-aware gating.}
\label{tab:supp-mfp-k}
\footnotesize
\setlength{\tabcolsep}{3pt}
\renewcommand{\arraystretch}{1.08}
\setlength{\aboverulesep}{0pt}
\setlength{\belowrulesep}{0pt}
\begin{tabular}{@{}>{\raggedright\arraybackslash}p{\dimexpr0.16\columnwidth-2\tabcolsep\relax}>{\centering\arraybackslash}p{\dimexpr0.42\columnwidth-2\tabcolsep\relax}>{\centering\arraybackslash}p{\dimexpr0.42\columnwidth-2\tabcolsep\relax}@{}}
\toprule
\rowcolor{blue!7}
\textbf{$K$} & \textbf{MFP Only} & \textbf{MFP + Gate} \\
\midrule
1 & 91.78\% & 92.00\% \\
2 & 92.00\% & 92.67\% \\
3 & 91.67\% & 93.11\% \\
\textbf{4} & \textbf{92.44\%} & \textbf{94.67\%} \\
5 & 92.33\% & 92.89\% \\
6 & 91.67\% & 92.22\% \\
\bottomrule
\end{tabular}
\end{table}

\textbf{Why performance saturates with more predicted futures.}

1) Future diversity saturates beyond four candidates.
Across the three multi-solution tasks, the fraction of
decisions with waypoint spread exceeding 2\,cm increases
from 9.92\% at $K=2$ to 11.32\% at $K=4$, but remains
at 11.26\% for $K=6$. The fraction of decisions selecting
a non-$F_0$ hypothesis likewise changes only slightly,
from 14.88\% at $K=4$ to 15.74\% at $K=6$
(\cref{tab:supp-future-diversity}).
These results indicate that additional hypotheses beyond
$K=4$ provide limited gains in measured future diversity.
Our selector minimizes cross-view heatmap inconsistency
rather than explicitly verifying target validity.
Additional hypotheses may therefore produce geometrically
consistent yet invalid action proposals.

\begin{table}[t]
\centering
\caption{\textbf{Future diversity and selection on multi-solution tasks.} Fraction of held-out decisions with waypoint spread greater than 2\,cm and fraction selecting a hypothesis other than $F_0$.}
\label{tab:supp-future-diversity}
\footnotesize
\setlength{\tabcolsep}{3pt}
\renewcommand{\arraystretch}{1.08}
\setlength{\aboverulesep}{0pt}
\setlength{\belowrulesep}{0pt}
\begin{tabular}{@{}>{\raggedright\arraybackslash}p{\dimexpr0.16\columnwidth-2\tabcolsep\relax}>{\centering\arraybackslash}p{\dimexpr0.42\columnwidth-2\tabcolsep\relax}>{\centering\arraybackslash}p{\dimexpr0.42\columnwidth-2\tabcolsep\relax}@{}}
\toprule
\rowcolor{blue!7}
\textbf{$K$} & \hd{\textbf{Spread $>2$\,cm}\\\textbf{(\%)}} & \hd{\textbf{Non-$F_0$}\\\textbf{selected (\%)}} \\
\midrule
2 & 9.92 & 10.52 \\
3 & 11.09 & 15.50 \\
4 & 11.32 & 14.88 \\
5 & 10.96 & 15.45 \\
6 & 11.26 & 15.74 \\
\bottomrule
\end{tabular}
\end{table}

2) GateNet rarely enables futures at $K=6$.
As shown in \cref{tab:supp-gate-k}, the GateNet behaves very differently for $K=4$ and $K=6$. At $K=4$, the threshold is 0.65, the gate is ON for 60.2\% of decisions, and the holdout AUC is 0.79. At $K=6$, the threshold rises to 0.95, while the ON rate falls to 10.4\% and the AUC is 0.59. Since future conditioning is used only when the predicted gate probability exceeds the threshold, the $K=6$ configuration behaves like a goal-OFF policy for most decisions. This provides a direct explanation for why adding futures may fail to help when paired with this GateNet; the lower AUC also indicates that the $K=6$ gate is less effective at separating useful from unhelpful futures on holdout data.

\begin{table}[t]
\centering
\caption{\textbf{GateNet statistics by number of predicted futures.} Threshold, gate ON rate, and holdout AUC for each $K$.}
\label{tab:supp-gate-k}
\footnotesize
\setlength{\tabcolsep}{3pt}
\renewcommand{\arraystretch}{1.08}
\setlength{\aboverulesep}{0pt}
\setlength{\belowrulesep}{0pt}
\begin{tabular}{@{}>{\raggedright\arraybackslash}p{\dimexpr0.13\columnwidth-2\tabcolsep\relax}>{\centering\arraybackslash}p{\dimexpr0.29\columnwidth-2\tabcolsep\relax}>{\centering\arraybackslash}p{\dimexpr0.29\columnwidth-2\tabcolsep\relax}>{\centering\arraybackslash}p{\dimexpr0.29\columnwidth-2\tabcolsep\relax}@{}}
\toprule
\rowcolor{blue!7}
\textbf{$K$} & \hd{\textbf{Gate threshold}\\$\tau$} & \hd{\textbf{Gate ON}\\\textbf{rate (\%)}} & \hd{\textbf{Holdout}\\\textbf{AUC}} \\
\midrule
1 & 0.35 & 67.6 & 0.69 \\
2 & 0.15 & 97.9 & 0.69 \\
3 & 0.35 & 38.3 & 0.61 \\
4 & 0.65 & 60.2 & 0.79 \\
5 & 0.80 & 41.9 & 0.56 \\
6 & 0.95 & 10.4 & 0.59 \\
\bottomrule
\end{tabular}
\end{table}

\subsection{Future Compression and Prediction}
\label{sec:supp-compression}

The following single-future diagnostics motivate predicting compact future codes and extending to multiple hypotheses. Directly predicting the full future feature grid can achieve high feature similarity while still missing the action-relevant change; compact codes make it practical to predict several alternative futures.

\begin{table*}[t]
\centering
\caption{\textbf{Earlier direct full-grid prediction results on held-out development decisions.} Future cosine compares predicted and target full features; change cosine compares their differences from the current feature. The 87.51\% BridgeVLA DFP success rate is from a historical TimeWAM v1 test (18 tasks, 25 episodes per task, five repeats); seeds were not fixed, and the evaluator and agent code differ from the current evaluation. The current-feature identity baseline has no corresponding closed-loop success measurement. The RVT-2 rate is from its separate single-future closed-loop experiment with oracle stage/target selection.}
\label{tab:dfp-full-feature}
\footnotesize
\setlength{\tabcolsep}{3pt}
\renewcommand{\arraystretch}{1.08}
\setlength{\aboverulesep}{0pt}
\setlength{\belowrulesep}{0pt}
\gatewamfit{\textwidth}{%
\begin{tabular}{lccccc}
\toprule
\rowcolor{blue!7}
\textbf{Predictor (feature space)} & \textbf{Channels} & \hd{\textbf{Normalized change}\\\textbf{MSE $\downarrow$}} & \hd{\textbf{Future}\\\textbf{cosine $\uparrow$}} & \hd{\textbf{Change}\\\textbf{cosine $\uparrow$}} & \hd{\textbf{Success}\\\textbf{(\%)}} \\
\midrule
Current feature (BridgeVLA) & 2048 & 0.996 & 0.994 & -- & -- \\
Direct DFP (BridgeVLA) & 2048 & 0.536 & 0.997 & 0.653 & 87.51 \\
DFP (RVT-2) & 128 & 0.142 & 0.955 & 0.922 & 81.1 \\
\bottomrule
\end{tabular}}
\end{table*}

\begin{figure*}[t]
\centering
\includegraphics[width=\textwidth]{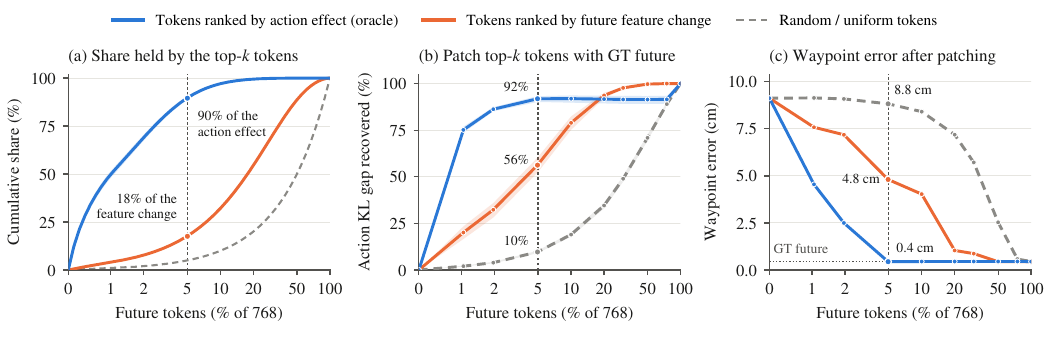}
\caption{\textbf{The policy uses only a sparse part of the predicted future.}
Oracle analysis of the frozen stage-1 policy on the 140 Stack Blocks development decisions (20 episodes) where the earlier single-future predictor changes the action distribution (KL to the ground-truth-goal action $\geq 0.1$).
A token is the full 2048-channel feature at one of the $3\times16\times16$ future positions.
(a)~Ranked by single-token effect on the action, the top 5\% of tokens (38 of 768) carry 90\% of the total effect, whereas the 5\% with the largest ground-truth feature change hold only 18\% of the change.
(b,c)~Replacing these 38 predicted tokens with ground truth recovers 92\% of the action gap and lowers the waypoint error from 9.1\,cm to the ground-truth-goal level (0.4\,cm); the same number of tokens chosen by feature change recovers 56\% (4.8\,cm), and random tokens 10\% (8.8\,cm).
Because these rankings and patched values use the ground-truth future, the figure is an offline diagnostic of action sensitivity.
Shading in (a,b): 95\% episode-bootstrap confidence intervals; (c) shows means.}
\label{fig:dfp-token-recovery}
\end{figure*}

\textbf{single-future predictor diagnostics.}
These results concern direct single-future prediction. The near-unity full-feature cosine partly reflects similarity between current and future grids; change cosine and normalized change MSE more directly measure whether the predicted future captures the relevant change. A separate oracle-patching analysis shows how policy diagnostics change when selected spatial tokens are replaced with their ground-truth values (\cref{fig:dfp-token-recovery})

For the earlier goal-conditioned BridgeVLA policy, teacher-forced stage-1 translation error is 4.6\,mm with a ground-truth goal, 12.7\,mm with its predicted goal, 13.6\,mm with the goal masked, and 30.9\,mm with a shuffled goal. 

The compressor maps the current grid and a future grid to 64 normalized 128-dimensional code slots. Its encoder projects standardized current features and future changes into 512-dimensional tokens with spatial and view embeddings; four cross-attention/self-attention blocks let learned queries summarize the 768 spatial tokens. The decoder reconstructs the full future grid as in \cref{eq:decode}. It is initialized from the earlier single-future transformer, with zero-initialized code cross-attention before each of its eight self-attention blocks. The encoder and decoder are trained jointly for compression and then frozen for MFP training. Training codes receive Gaussian noise with standard deviation 0.1.

For standardized flattened changes
\[
\mathbf{v}=(\widehat{\mathbf{z}}_g-\zt)\oslash\boldsymbol{\sigma}_{\Delta},
\qquad
\mathbf{v}^{*}=(\mathbf{z}_g-\zt)\oslash\boldsymbol{\sigma}_{\Delta},
\]
the progress loss penalizes both direction and magnitude errors:
\begin{equation}
\mathcal{L}_{\mathrm{prog}}=
\left(1-\frac{\langle\mathbf{v},\mathbf{v}^{*}\rangle}
{\|\mathbf{v}^{*}\|_2^2}\right)^2+
\left(1-\frac{\|\mathbf{v}\|_2}{\|\mathbf{v}^{*}\|_2}\right)^2.
\label{eq:supp-progress}
\end{equation}
Denominators are clamped for numerical stability. The compressor objective is
$\mathcal{L}_{\mathrm{rec}}+0.5\mathcal{L}_{\mathrm{prog}}$.

\subsection{Why Gate?}

\begin{figure*}[t]
  \centering
  \includegraphics[width=\textwidth]{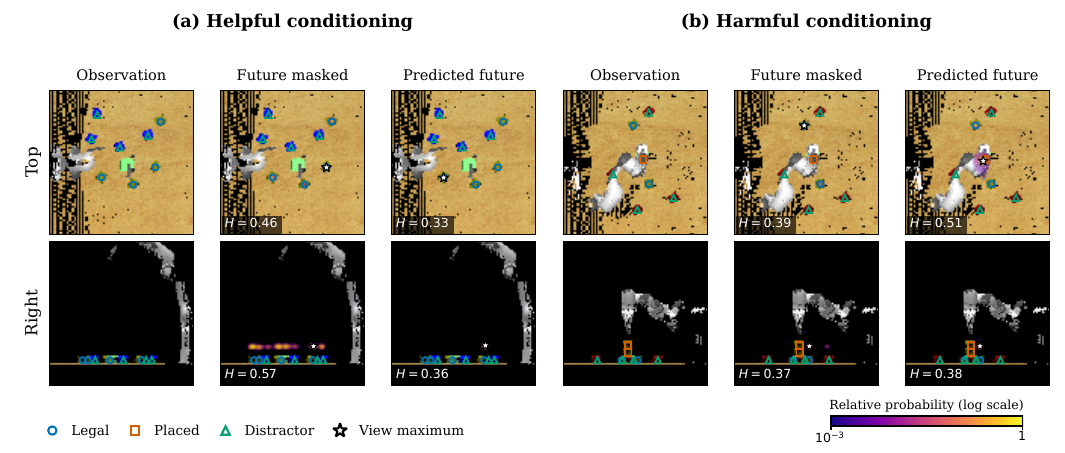}
  \caption{\textbf{Predicted futures can resolve spatial ambiguity, but can also misdirect localization.}
  Stage-1 translation distributions from the same policy with its future input masked or conditioned on a single-future prediction, on identical observations and histories.
  (a) The masked distribution has competing modes across views and its final 3D action aims between blocks; conditioning selects a legal block and completes the pick.
  (b) Conditioning shifts attention from a legal block to an existing stack and undoes a placement in both branch repeats.
  All panels have identical square dimensions and show the full $224\times224$ view at the same scale.
  Rows show top and right projections; stars mark per-view maxima, which need not coincide with the final action obtained by 3D fusion and refinement.
  Heat uses a common relative log scale over three decades, normalized by each map's maximum; $H$ denotes entropy divided by the log of the number of pixels.
  Object classes are privileged annotations used only for analysis.
  Examples are selected from eight Stack Blocks training episodes; they illustrate mechanisms rather than held-out gains.}
  \label{fig:future-localization}
\end{figure*}

The figure shows an exploratory Stack Blocks training-split diagnostic using eight episodes (142 decisions). At the first pick, the masked policy has multiple significant top-view heatmap peaks in seven of eight episodes; predicted-future conditioning produces one in all eight. A peak is a local maximum after $3\times3$ smoothing, separated by at least 10 pixels and at least 10\% of the largest peak. Because multiple peaks can correspond to legal actions, we assess peak concentration alongside the matched short-branch outcomes. In three illustrated cases, however, the masked policy aims between blocks and misses, while future-conditioned prediction selects a legal block and completes the pick in matched short branches.

The same diagnostic also contains harmful cases: among 16 later pick choices, future-conditioned prediction targets an already-placed block three times, empty space twice, and a distractor once, while the masked policy targets a legal block in 15 of 16. Pooling this diagnostic with three earlier training episodes gives 104 matched pick-need decisions. On the 29 decisions with first-action translations differing by at least 1\,cm, Goal-On peak probability separates harmful from benign conditioning with AUROC 0.84 (episode-bootstrap 95\% CI $[0.74,0.99]$); Off--On JS divergence gives 0.43. These exploratory associations characterize the earlier single-future diagnostic.

\section{Additional Method Details}
\label{sec:supp-method}

\subsection{Stage Labels and Future-Set Construction}
\label{sec:supp-future-data}

The 18 RLBench tasks are represented by eight typed stage classes and 48 task-qualified targets, with repeated stages for tasks involving multiple objects. A stage-end future is the observation at the completion of the current stage, determined from task predicates such as a grasped object moving with the gripper and being lifted by at least 20\,mm, or a placement detector becoming satisfied after release.

The 1{,}800 demonstrations yield 11{,}925 labeled stage/future pairs; 96.5\% have simulator-verified completion. After alignment to policy keyframe transitions, 11{,}675 pairs remain: 9{,}329 training and 2{,}346 development decisions, split by demonstration episode. A demonstration supplies one valid continuation but may not enumerate all valid outcomes. We therefore add counterfactual future sets for selected training scenes in Stack Blocks, Place Cups, and Stack Cups. Candidate alternatives are executed from restored states and checked by replaying the remaining demonstration with object roles exchanged. The resulting sets are marked complete only within the tested candidate pool; other examples are treated as partially observed sets. All future images are encoded by the frozen visual backbone, and simulator state is used only to construct training labels.

MFP has 12 transformer blocks, width 768, and 12 attention heads. Each of its $K\times64$ queries combines a hypothesis embedding with a code-slot embedding and attends to current/history features. Stage and target embeddings condition the current-frame context. The predictor outputs four $64\times128$ codes and one score logit per hypothesis; its decoded outputs are full $3\times16\times16\times2048$ feature grids.

For set supervision, Hungarian matching on code MSE associates predicted hypotheses with available targets. Matched hypotheses have weight one. Unmatched hypotheses are assigned to their nearest known target with weight one for complete sets and 0.05 for incomplete sets. The code and score losses use all predictions; decoded-feature and progress losses evaluate up to 16 weighted assignments per batch. The score loss is binary cross-entropy: all hypotheses are positive for complete sets, while only matched hypotheses are positive for incomplete sets.

\subsection{Action Fusion and Confidence Gate}
\label{sec:supp-gate}

SCFF and GateNet serve complementary roles in future
conditioning. SCFF continuously modulates future
features according to the estimated manipulation stage,
whereas GateNet performs discrete selection between
future-conditioned and goal-off coarse proposals
before fine-stage refinement.

The coarse attention block has 384-dimensional representations and six heads. Its locality bias is shared across past slots, uses a separate future-source bias, and is initialized to $\log(768-1)$ so that, under equal content logits, half the attention mass goes to the spatially aligned token. The residual output projection is zero-initialized. The selected future is then passed to a separate fine-stage cross-attention block, which uses no pixel-alignment prior.

GateNet's inputs include predicted codes and scores, per-hypothesis heatmap peaks and entropies, reprojection errors, latent/waypoint dispersion, distances to selected and goal-off waypoints, candidate actions and their disagreement, pooled current/history features, stage/target predictions and confidence, robot state, and executed-action history. Shared token and hypothesis encoders produce 128-dimensional embeddings, pooled by mean, max, and selected-hypothesis features. These features and global signals feed a 512-dimensional MLP with three residual blocks.

Gate supervision comes from matched-state counterfactual rollouts. Each branch executes its first action and follows the same continuation policy for up to three decisions; meaningfully different actions receive two repeats. Simulator-based utility rewards stage progress, task success, and new grasps, and penalizes regression, undo, missed grasps, and execution errors. A pair is labeled helpful or harmful only if its mean utility difference exceeds $+0.2$ or $-0.2$, respectively, with no repeat reversing the sign. Ambiguous and invalid branches are excluded. Twenty percent of training episodes are held out for early stopping and threshold selection; the frozen threshold is $\tau=0.65$. Simulator information is used only for training labels.

\subsection{Training Schedule and Baseline Configurations}
\label{sec:supp-training}

Training is staged. First, the future-conditioned policy learns SCFF, coarse and fine future attention, and the action heads from ground-truth goals with goal dropout 0.2; the PaliGemma backbone, memories, keyframe selector, and stage classifiers remain frozen. Second, the compressor is trained, frozen, and used to train MFP. The selected compressor uses $64\times128$ codes and is adapted on 16{,}739 training pairs; the 116.0\,M-parameter MFP uses 11{,}541 training states, AdamW with learning rate $10^{-4}$, and batch size 8. Compressor selection uses development-set heatmap fidelity under the frozen policy. Finally, the 2.55\,M-parameter GateNet is trained while MFP and the action policy remain frozen.

The earlier single-future baseline directly predicts one spatial future grid with an eight-layer, width-512 transformer trained on standardized future-change MSE. The oracle-goal control uses a stored demonstration stage-end grid and ground-truth stage label available only under oracle supervision. A separate earlier continuous-confidence ablation scales attention residuals; the MFP GateNet in the main paper instead selects between coarse-stage proposals.

\section{Additional Experimental Results}
\label{sec:supp-analysis}

\subsection{COLOSSEUM Per-Task Results}
\label{sec:supp-colosseum}

Table~\ref{tab:colosseum-task} presents the detailed performance of GateWAM across COLOSSEUM tasks and settings. Each result reports the mean success rate and sample standard deviation over three independent runs, with 25 official test episodes per applicable task-setting pair in each run. GateWAM achieves an average success rate of 66.2\% across the 14 benchmark settings, compared with 73.2$\pm$1.7\% under the Original setting.
The combined perturbation setting poses the greatest
challenge, with a success rate of 34.1$\pm$0.7\%.All reported results are based on three completed evaluation runs.

\begin{table*}[t]
\centering
\caption{\textbf{Per-task COLOSSEUM results by setting.}
GateWAM success rates (\%) are reported as mean
$\pm$ sample standard deviation over three runs,
with 25 official test episodes per applicable
task-setting pair in each run. A dash denotes a
non-applicable setting. Task Mean averages all
applicable settings, including Original, while
Setting Mean averages applicable tasks. The overall
benchmark aggregate averages the 14 benchmark
settings, excluding Original.}
\label{tab:colosseum-task}
\setlength{\tabcolsep}{2.6pt}
\renewcommand{\arraystretch}{1.08}
\scriptsize
\resizebox{\textwidth}{!}{%
\begin{tabular}{@{}l*{16}{c}@{}}
\toprule
\rowcolor{blue!7}
\textbf{Task}
& \rotatebox{90}{\textbf{Original}}
& \rotatebox{90}{\textbf{All Perturb.}}
& \rotatebox{90}{\textbf{MO Color}}
& \rotatebox{90}{\textbf{RO Color}}
& \rotatebox{90}{\textbf{MO Texture}}
& \rotatebox{90}{\textbf{RO Texture}}
& \rotatebox{90}{\textbf{MO Size}}
& \rotatebox{90}{\textbf{RO Size}}
& \rotatebox{90}{\textbf{Light Color}}
& \rotatebox{90}{\textbf{Table Color}}
& \rotatebox{90}{\textbf{Table Texture}}
& \rotatebox{90}{\textbf{Distractor}}
& \rotatebox{90}{\textbf{Background Texture}}
& \rotatebox{90}{\textbf{RLBench}}
& \rotatebox{90}{\textbf{Camera Pose}}
& \rotatebox{90}{\textbf{Task Mean}} \\
\midrule
Basketball in Hoop & 100.0\std{0.0} & 50.7\std{4.6} & 94.7\std{2.3} & 100.0\std{0.0} & 92.0\std{0.0} & -- & 100.0\std{0.0} & 88.0\std{0.0} & 98.7\std{2.3} & 98.7\std{2.3} & 100.0\std{0.0} & 86.7\std{2.3} & 100.0\std{0.0} & 98.7\std{2.3} & 100.0\std{0.0} & 93.4\std{0.6} \\
Close Box & 94.7\std{2.3} & 92.0\std{4.0} & 94.7\std{2.3} & -- & -- & -- & 96.0\std{4.0} & -- & 92.0\std{8.0} & 100.0\std{0.0} & 100.0\std{0.0} & 96.0\std{4.0} & 94.7\std{2.3} & 98.7\std{2.3} & 94.7\std{2.3} & 95.8\std{0.4} \\
Close Laptop Lid & 100.0\std{0.0} & 21.3\std{18.0} & 100.0\std{0.0} & -- & -- & -- & 13.3\std{6.1} & -- & 100.0\std{0.0} & 100.0\std{0.0} & 100.0\std{0.0} & 100.0\std{0.0} & 96.0\std{0.0} & 96.0\std{0.0} & 100.0\std{0.0} & 84.2\std{1.1} \\
Empty Dishwasher & 16.0\std{8.0} & 5.3\std{2.3} & 18.7\std{10.1} & 24.0\std{4.0} & -- & 26.7\std{8.3} & 45.3\std{12.2} & 12.0\std{10.6} & 10.7\std{8.3} & 17.3\std{2.3} & 9.3\std{6.1} & 13.3\std{9.2} & 16.0\std{10.6} & 8.0\std{4.0} & 14.7\std{8.3} & 17.0\std{1.2} \\
Get Ice from Fridge & 92.0\std{0.0} & 32.0\std{4.0} & 93.3\std{2.3} & 93.3\std{2.3} & 98.7\std{2.3} & -- & 93.3\std{2.3} & 92.0\std{0.0} & 94.7\std{2.3} & 100.0\std{0.0} & 93.3\std{2.3} & 90.7\std{6.1} & 97.3\std{2.3} & 94.7\std{2.3} & 100.0\std{0.0} & 90.4\std{0.9} \\
Hockey & 77.3\std{8.3} & 10.7\std{4.6} & 50.7\std{9.2} & 54.7\std{15.1} & -- & 41.3\std{2.3} & 52.0\std{8.0} & 66.7\std{8.3} & 46.7\std{2.3} & 72.0\std{4.0} & 57.3\std{4.6} & 26.7\std{4.6} & 62.7\std{10.1} & 50.7\std{6.1} & 64.0\std{8.0} & 52.4\std{2.1} \\
Insert Onto Square Peg & 25.3\std{10.1} & 25.3\std{4.6} & 22.7\std{2.3} & 40.0\std{4.0} & -- & 42.7\std{6.1} & 13.3\std{8.3} & 17.3\std{6.1} & 28.0\std{8.0} & 38.7\std{6.1} & 25.3\std{2.3} & 37.3\std{8.3} & 34.7\std{2.3} & 32.0\std{4.0} & 30.7\std{2.3} & 29.5\std{1.3} \\
Meat on Grill & 100.0\std{0.0} & 82.7\std{2.3} & 96.0\std{0.0} & 100.0\std{0.0} & -- & -- & 100.0\std{0.0} & -- & 100.0\std{0.0} & 100.0\std{0.0} & 100.0\std{0.0} & 100.0\std{0.0} & 100.0\std{0.0} & 100.0\std{0.0} & 100.0\std{0.0} & 98.2\std{0.2} \\
Move Hanger & 44.0\std{4.0} & 16.0\std{4.0} & 60.0\std{4.0} & 45.3\std{8.3} & -- & -- & -- & -- & 64.0\std{0.0} & 64.0\std{0.0} & 40.0\std{4.0} & 57.3\std{6.1} & 42.7\std{2.3} & 42.7\std{2.3} & 21.3\std{4.6} & 45.2\std{1.2} \\
Open Drawer & 100.0\std{0.0} & 73.3\std{12.9} & 100.0\std{0.0} & -- & -- & -- & 93.3\std{2.3} & -- & 97.3\std{2.3} & 100.0\std{0.0} & 100.0\std{0.0} & 77.3\std{2.3} & 100.0\std{0.0} & 100.0\std{0.0} & 100.0\std{0.0} & 94.7\std{0.8} \\
Place Wine at Rack Location & 96.0\std{4.0} & 56.0\std{8.0} & 93.3\std{2.3} & 96.0\std{4.0} & -- & 98.7\std{2.3} & 90.7\std{2.3} & 96.0\std{4.0} & 96.0\std{4.0} & 97.3\std{2.3} & 98.7\std{2.3} & 73.3\std{6.1} & 96.0\std{4.0} & 94.7\std{2.3} & 98.7\std{2.3} & 91.5\std{1.6} \\
Put Money in Safe & 89.3\std{2.3} & 20.0\std{0.0} & 78.7\std{8.3} & 82.7\std{12.2} & 72.0\std{4.0} & 76.0\std{10.6} & 89.3\std{2.3} & -- & 78.7\std{2.3} & 77.3\std{2.3} & 82.7\std{8.3} & 81.3\std{6.1} & 84.0\std{4.0} & 76.0\std{4.0} & 68.0\std{6.9} & 75.4\std{1.0} \\
Reach and Drag & 97.3\std{4.6} & 6.7\std{2.3} & 94.7\std{2.3} & 93.3\std{4.6} & 92.0\std{4.0} & 93.3\std{2.3} & 96.0\std{4.0} & 88.0\std{4.0} & 97.3\std{2.3} & 93.3\std{6.1} & 82.7\std{8.3} & 77.3\std{4.6} & 94.7\std{4.6} & 97.3\std{2.3} & 94.7\std{2.3} & 86.6\std{1.5} \\
Scoop with Spatula & 88.0\std{10.6} & 25.3\std{8.3} & 86.7\std{6.1} & 97.3\std{2.3} & 90.7\std{9.2} & 94.7\std{6.1} & 76.0\std{13.9} & 80.0\std{8.0} & 86.7\std{10.1} & 97.3\std{2.3} & 88.0\std{4.0} & 68.0\std{6.9} & 92.0\std{8.0} & 88.0\std{0.0} & 94.7\std{2.3} & 83.6\std{0.9} \\
Setup Chess & 25.3\std{6.1} & 1.3\std{2.3} & 4.0\std{4.0} & 14.7\std{2.3} & 16.0\std{4.0} & -- & 21.3\std{10.1} & -- & 24.0\std{4.0} & 14.7\std{10.1} & 26.7\std{8.3} & 10.7\std{2.3} & 25.3\std{2.3} & 24.0\std{6.9} & 20.0\std{0.0} & 17.5\std{2.5} \\
Slide Block to Target & 100.0\std{0.0} & 41.3\std{6.1} & 92.0\std{0.0} & -- & 100.0\std{0.0} & -- & -- & -- & 100.0\std{0.0} & 100.0\std{0.0} & 100.0\std{0.0} & 93.3\std{4.6} & 100.0\std{0.0} & 100.0\std{0.0} & 100.0\std{0.0} & 93.3\std{0.9} \\
Stack Cups & 33.3\std{10.1} & 8.0\std{6.9} & 42.7\std{6.1} & -- & 34.7\std{6.1} & -- & 36.0\std{6.9} & -- & 38.7\std{8.3} & 24.0\std{12.0} & 30.7\std{10.1} & 12.0\std{4.0} & 36.0\std{17.4} & 33.3\std{2.3} & 36.0\std{6.9} & 30.4\std{1.9} \\
Straighten Rope & 86.7\std{8.3} & 26.7\std{2.3} & 81.3\std{8.3} & -- & 65.3\std{16.2} & -- & -- & -- & 76.0\std{4.0} & 76.0\std{6.9} & 74.7\std{6.1} & 77.3\std{6.1} & 74.7\std{2.3} & 76.0\std{0.0} & 74.7\std{14.0} & 71.8\std{3.3} \\
Turn Oven On & 98.7\std{2.3} & 88.0\std{0.0} & 94.7\std{2.3} & -- & -- & -- & 90.7\std{6.1} & -- & 97.3\std{2.3} & 98.7\std{2.3} & 97.3\std{2.3} & 93.3\std{6.1} & 100.0\std{0.0} & 94.7\std{4.6} & 92.0\std{4.0} & 95.0\std{1.2} \\
Wipe Desk & 0.0\std{0.0} & 0.0\std{0.0} & 0.0\std{0.0} & 0.0\std{0.0} & 0.0\std{0.0} & -- & 0.0\std{0.0} & -- & 0.0\std{0.0} & 0.0\std{0.0} & 0.0\std{0.0} & 0.0\std{0.0} & 0.0\std{0.0} & 0.0\std{0.0} & 0.0\std{0.0} & 0.0\std{0.0} \\
\midrule
\textbf{Setting Mean} & 73.2\std{1.7} & 34.1\std{0.7} & 69.9\std{1.3} & 64.7\std{3.4} & 66.1\std{0.2} & 67.6\std{2.2} & 65.1\std{1.2} & 67.5\std{4.3} & 71.3\std{1.3} & 73.5\std{0.7} & 70.3\std{1.0} & 63.6\std{1.7} & 72.3\std{2.4} & 70.3\std{0.7} & 70.2\std{0.7} & 66.2\std{0.2} \\
\bottomrule
\end{tabular}}
\end{table*}

In a matched-action analysis of 639 decisions, a ground-truth goal materially changes 16.3\% of actions, compared with 5.6\% changes between the masked model and the released policy. Changes occur during pick, transit, and placement decisions, consistent with the goal disambiguating which object or placement to target. Across tasks, action changes track sensitivity to an incorrect goal (Spearman $\rho=0.78$).

\section{Task Visualization}
\label{sec:supp-vis}
\subsection{RLbench Task Visualization}
\begin{figure*}[t]
\centering
\newcommand{\rlbtaskcell}[2]{\begin{minipage}[t]{0.322\textwidth}\centering{\footnotesize #1}\par\vspace{1.5pt}\includegraphics[width=\linewidth]{figures/rlbench_tasks/#2.jpg}\end{minipage}}
\rlbtaskcell{Close Jar}{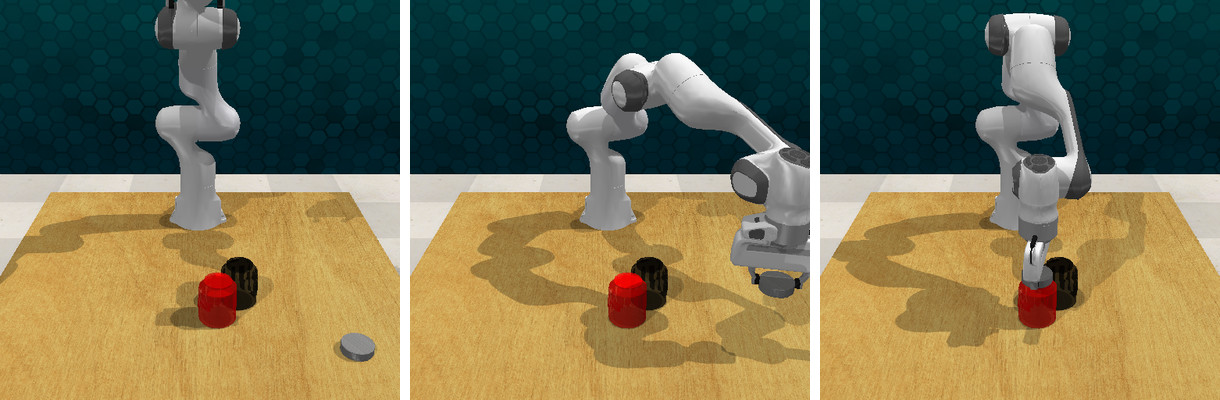}\hfill\rlbtaskcell{Drag Stick}{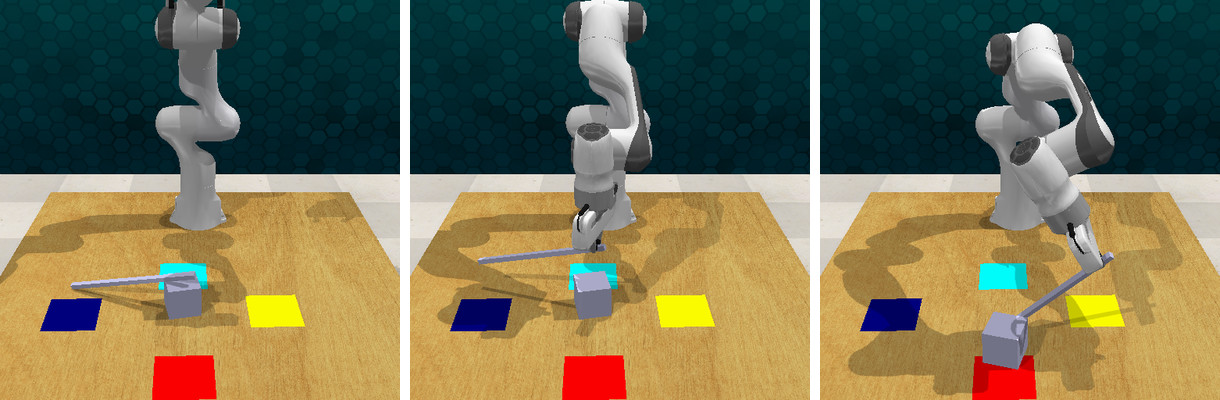}\hfill\rlbtaskcell{Insert Peg}{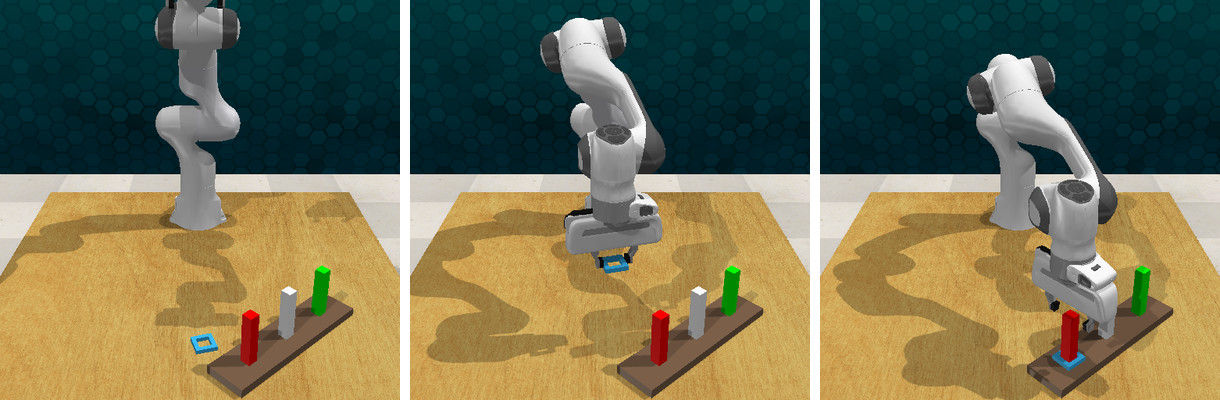}\par\vspace{7pt}
\rlbtaskcell{Meat off Grill}{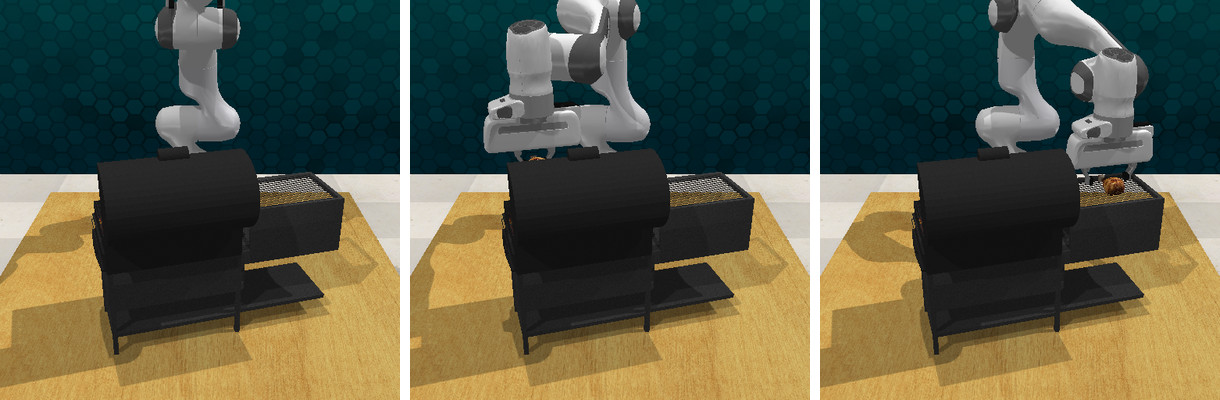}\hfill\rlbtaskcell{Open Drawer}{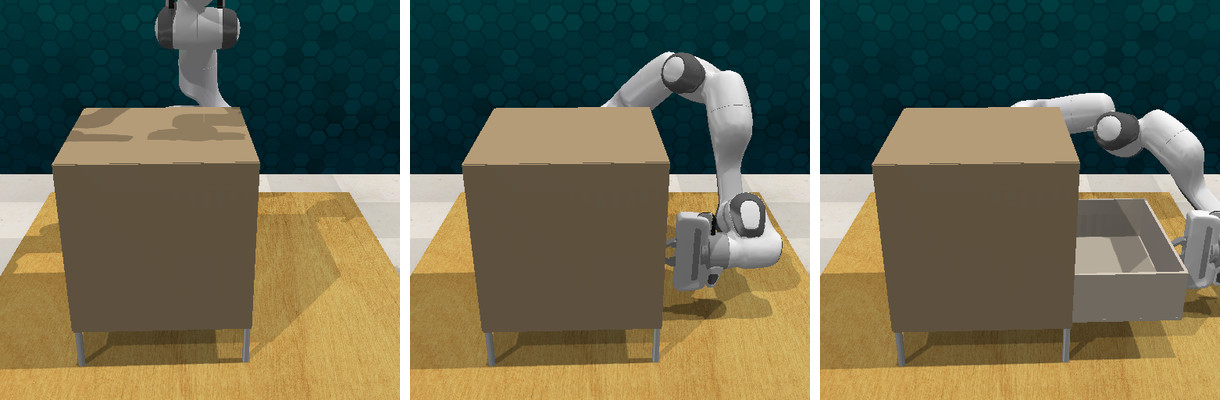}\hfill\rlbtaskcell{Place Cups}{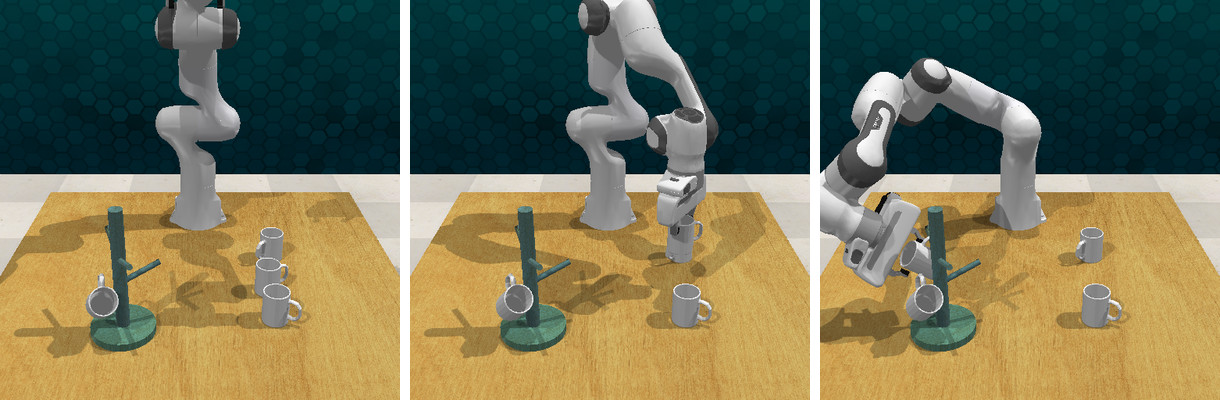}\par\vspace{7pt}
\rlbtaskcell{Place Wine}{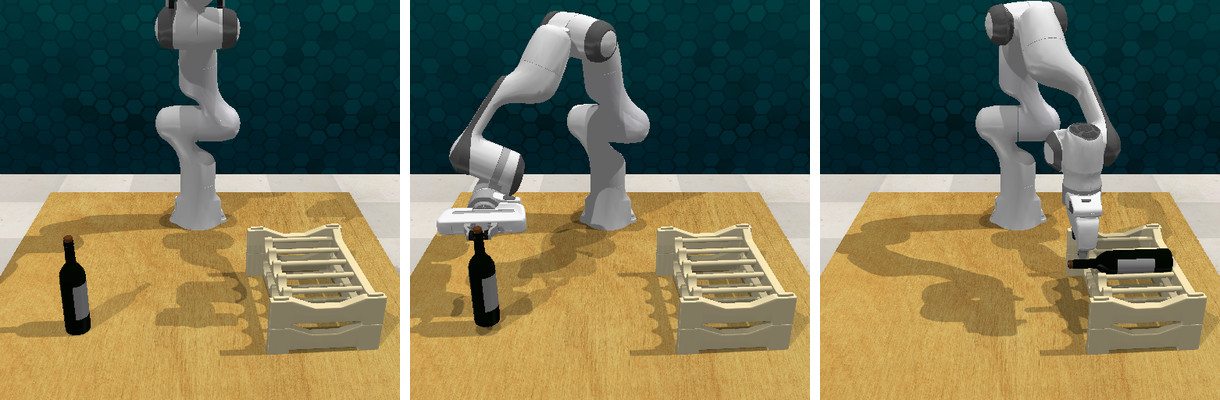}\hfill\rlbtaskcell{Push Buttons}{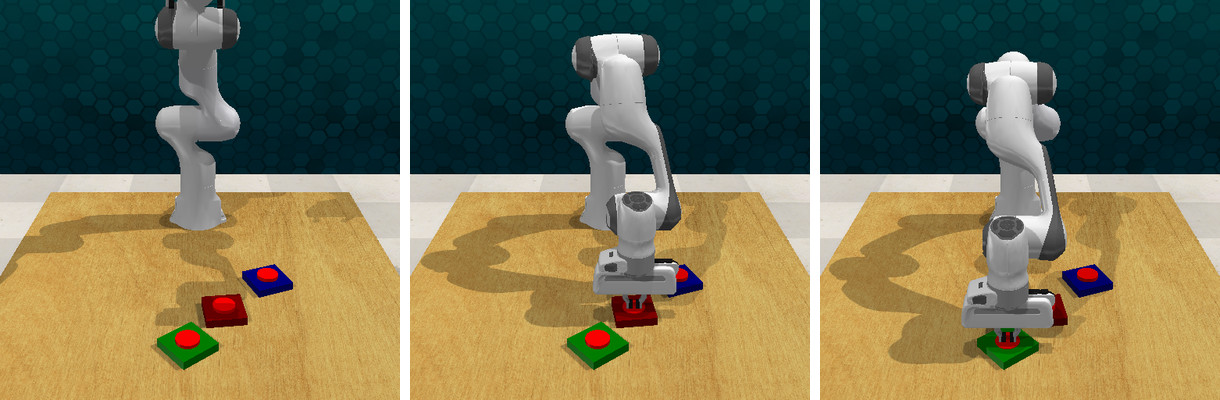}\hfill\rlbtaskcell{Put in Cupboard}{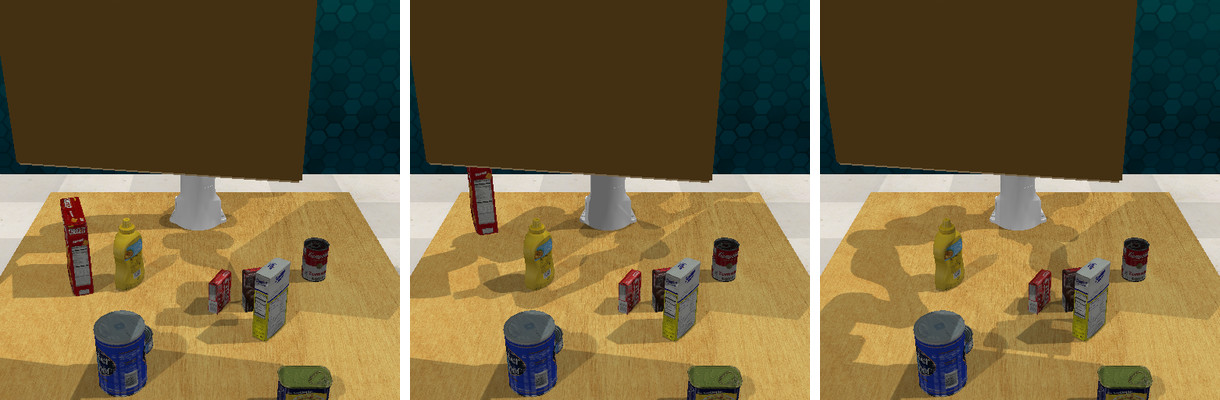}\par\vspace{7pt}
\rlbtaskcell{Put in Drawer}{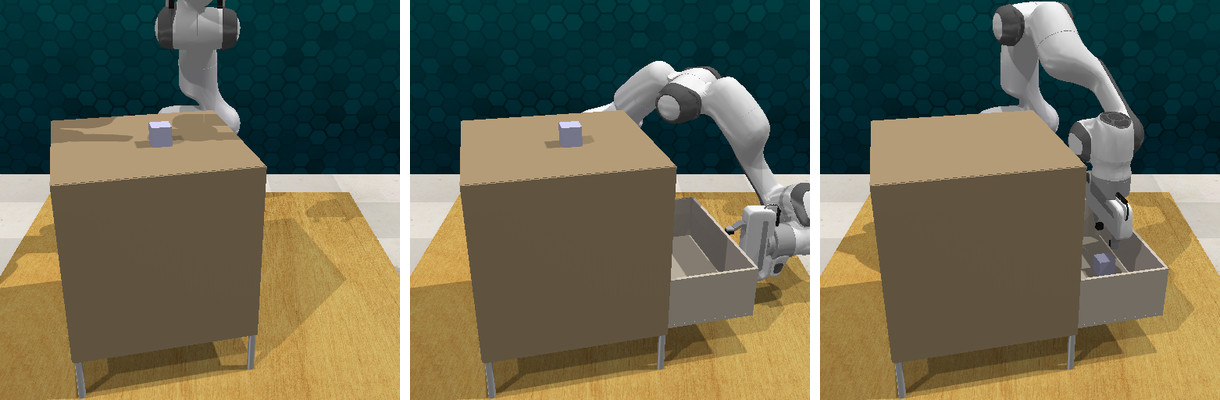}\hfill\rlbtaskcell{Put in Safe}{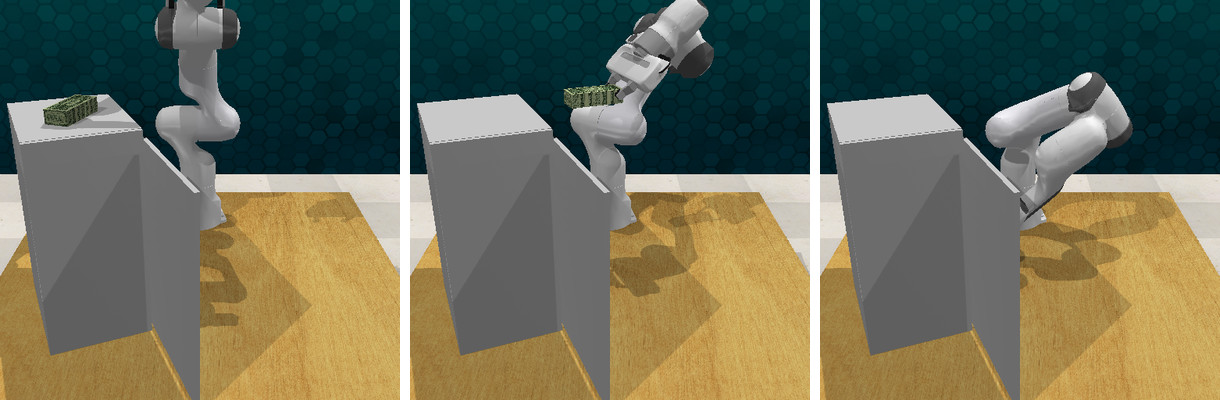}\hfill\rlbtaskcell{Screw Bulb}{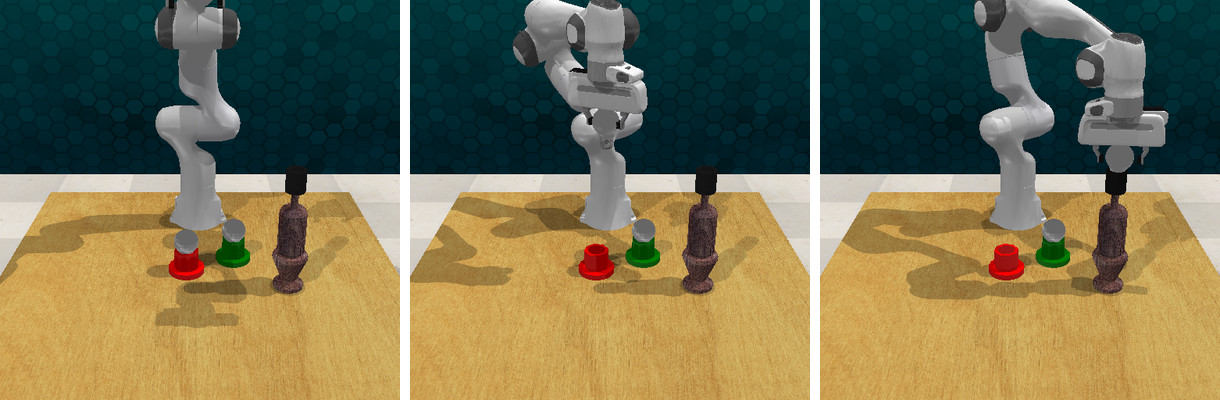}\par\vspace{7pt}
\rlbtaskcell{Slide Block}{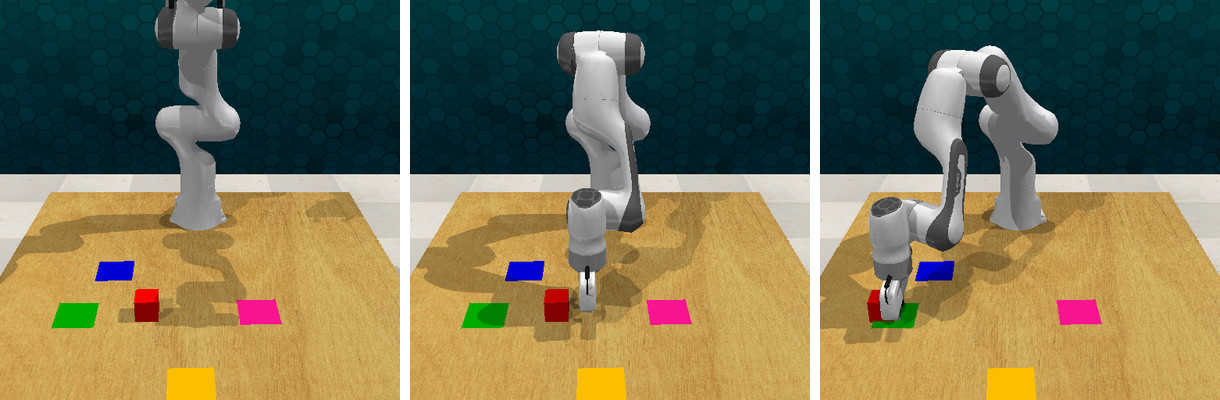}\hfill\rlbtaskcell{Sort Shape}{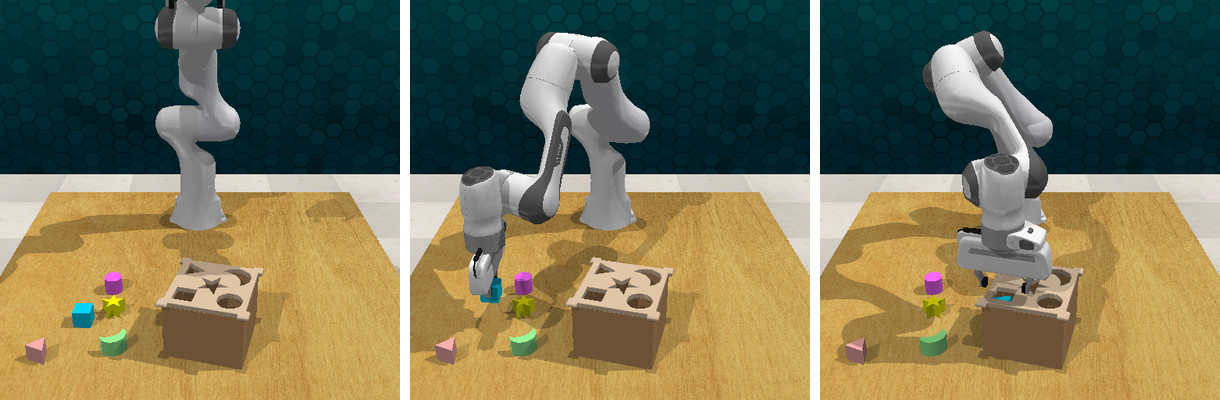}\hfill\rlbtaskcell{Stack Blocks}{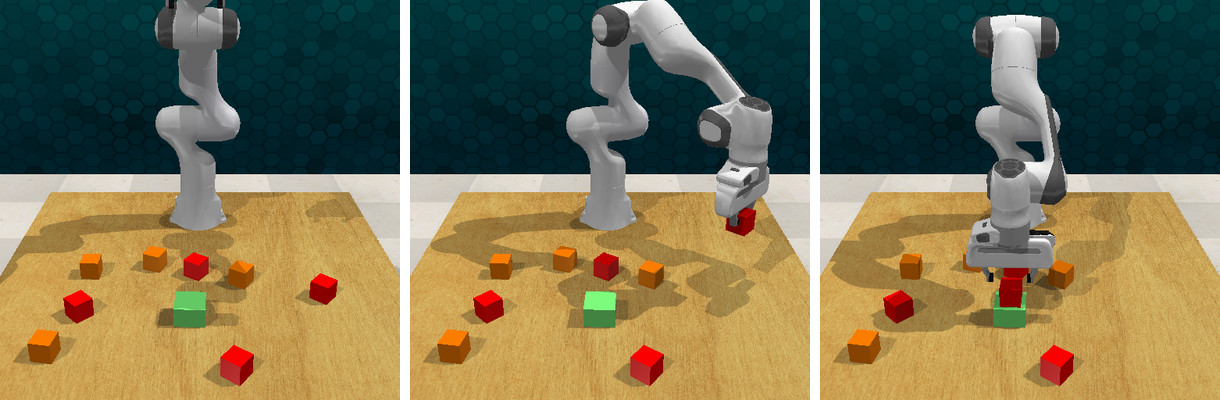}\par\vspace{7pt}
\rlbtaskcell{Stack Cups}{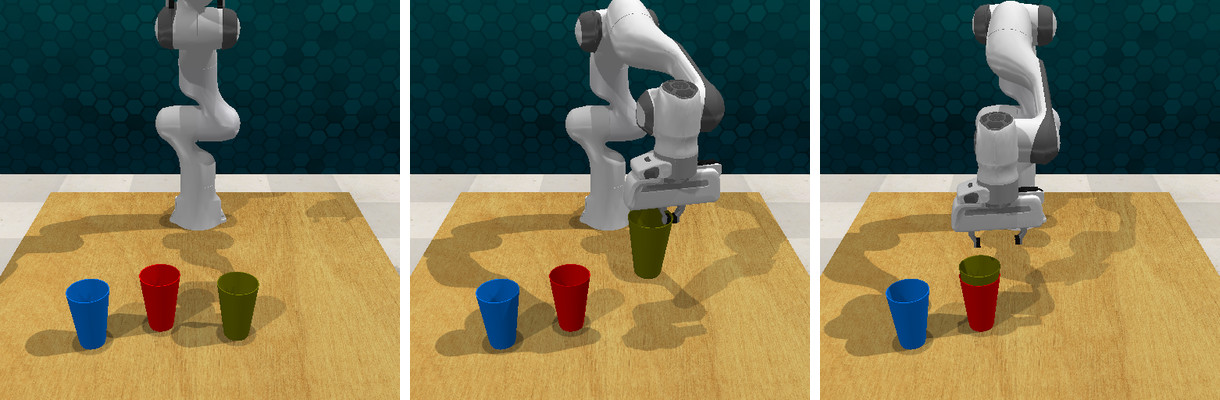}\hfill\rlbtaskcell{Sweep to Dustpan}{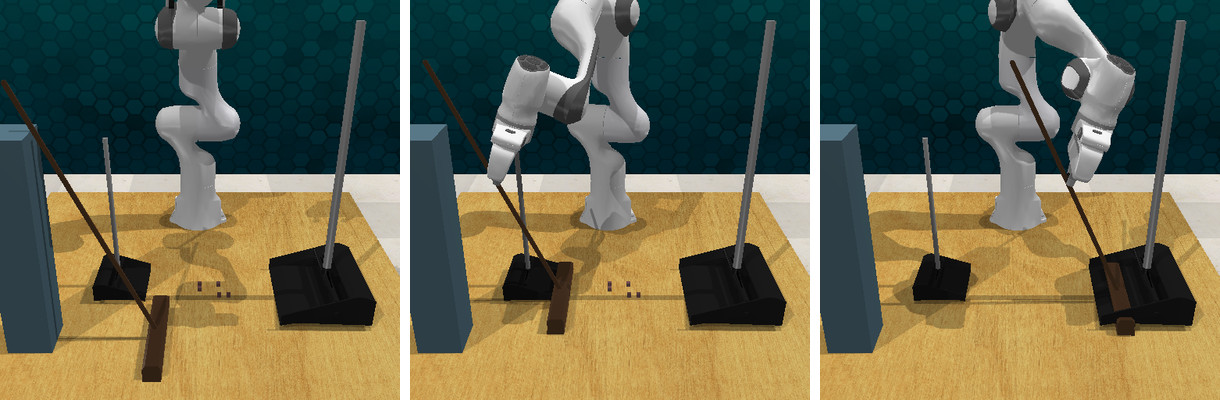}\hfill\rlbtaskcell{Turn Tap}{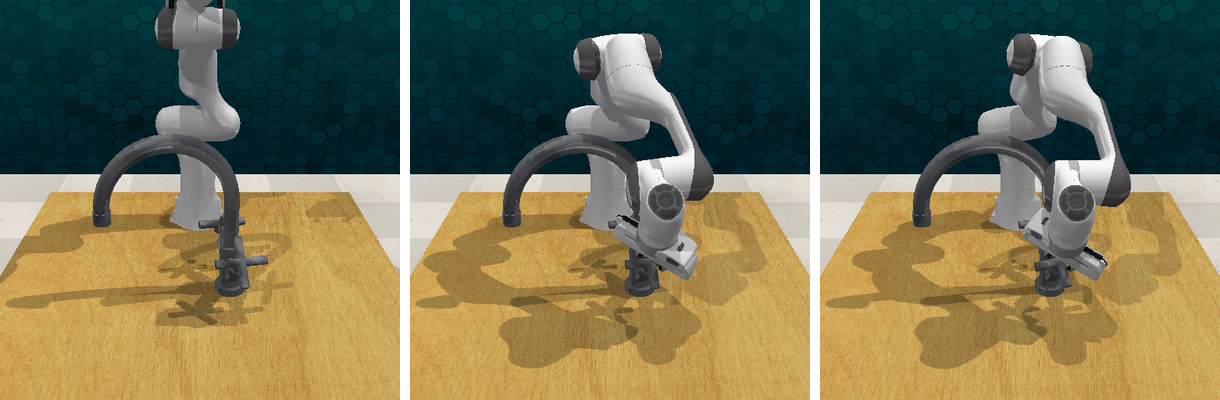}\par
\caption{\textbf{The 18 RLBench tasks.} Each task shows the initial scene followed by two stage goals, i.e., stage-end observations used as future goals. Stack Blocks, Stack Cups and Place Cups show the pick and placement goals of one block or cup; Slide Block has a single stage, so its middle frame is an intermediate keyframe. }
\label{fig:supp-rlbench-tasks}
\end{figure*}

\Cref{fig:supp-rlbench-tasks} shows the 18 RLBench tasks used in our simulation experiments, in the order of \cref{tab:rlbench_selected}. The stage goals are determined by the same stage rules as the training labels (\cref{sec:supp-future-data}).

\subsection{Real Task Visualization}
\label{sec:supp-vis_real}

\begin{figure*}[t]
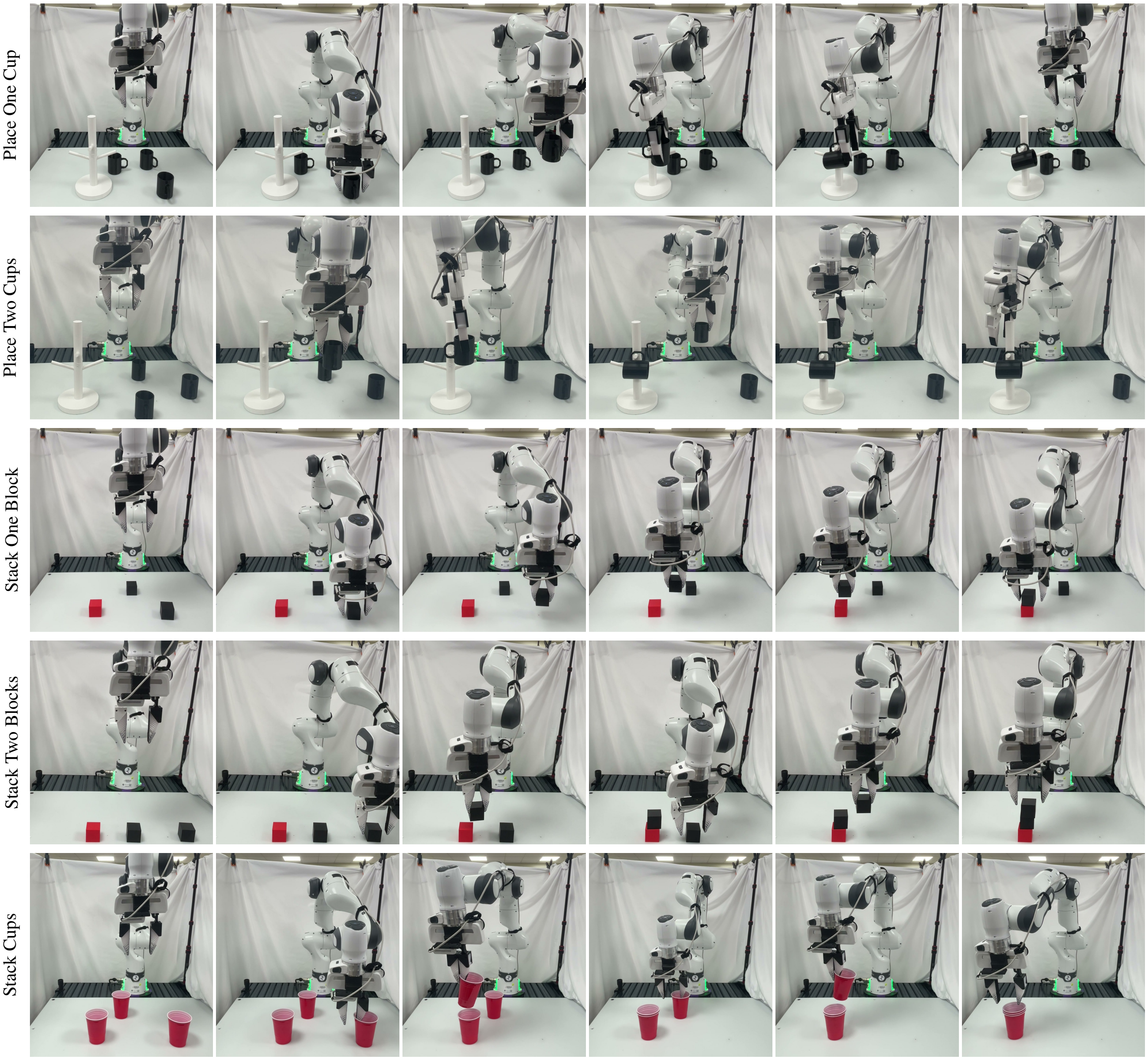

\centering
\newcommand{\realframe}[2]{\includegraphics[width=\dimexpr(\textwidth-13pt-7.5pt)/6\relax]{figures/#1/#1_#2.jpg}}
\newcommand{\realtaskrow}[2]{%
  \noindent\parbox[c]{10pt}{\centering\rotatebox{90}{\footnotesize #1}}\hfill
  \parbox[c]{\dimexpr\textwidth-13pt\relax}{%
    \realframe{#2}{1}\hfill\realframe{#2}{2}\hfill\realframe{#2}{3}\hfill
    \realframe{#2}{4}\hfill\realframe{#2}{5}\hfill\realframe{#2}{6}}\par}
\realtaskrow{Place One Cup}{place_one_cup}\vspace{3pt}
\realtaskrow{Place Two Cups}{place_two_cups}\vspace{3pt}
\realtaskrow{Stack One Block}{stack_one_block}\vspace{3pt}
\realtaskrow{Stack Two Blocks}{stack_two_blocks}\vspace{3pt}
\realtaskrow{Stack Cups}{stack_cups}
\caption{\textbf{Real-robot keyframe sequences.} Each row shows six frames of one execution from left to right.}
\label{fig:supp-real-keyframes}
\end{figure*}

\Cref{fig:supp-real-keyframes} presents representative keyframe sequences from five real-world manipulation configurations, including placing one or two cups on a holder, stacking one or two blocks, and stacking cups. Each row illustrates six consecutive stages of a representative execution, highlighting the robot's progression through object approach, grasping, transport, and placement. These visualizations demonstrate GateWAM's ability to execute multi-stage manipulation behaviors across different object arrangements. Additional full-length execution videos are included in the supplementary materials.

\end{document}